\documentclass[letterpaper, 10 pt, conference]{ieeeconf}  %

\IEEEoverridecommandlockouts                              %

\usepackage{cuted}
\usepackage{setspace}
\usepackage{graphicx} 
\usepackage{amsmath,amssymb}
\usepackage{mathtools}
\usepackage[ruled,vlined,linesnumbered]{algorithm2e}
\SetAlFnt{\small}
\SetAlCapFnt{\small}
\SetAlCapNameFnt{\small}
\usepackage{microtype}
\usepackage[colorlinks=true,linkcolor=black,citecolor=black,urlcolor=blue]{hyperref}
\usepackage{booktabs}
\usepackage{wrapfig}
\usepackage{multirow}
\usepackage{textcomp}
\usepackage{cite}

\makeatletter
\def\@IEEEtablestring{disable-smallcaps-table-captions}
\def\fnum@table{Table~\thetable}
\makeatother

\title{\LARGE \bf
What Can My Robot Do? \\ Revealing Policy Modes through Guided Diffusion for Shared Autonomy
}

\author{}
\IEEEaftertitletext{\vspace{-2\baselineskip}}
\author{Y. Isabel Liu$^{\dagger *}$, Abraham George$^{\ddagger}$, Dong-Ki Kim$^{\ddagger}$, Rumi Loghmani$^{\ddagger}$, \\Shayegan Omidshafiei$^{\ddagger}$, Tom Silver$^{\S}$, Mohamed Kari$^{\ddagger}$
\thanks{$^{\dagger}$ MIT CSAIL $\quad ^{\ddagger}$ FieldAI $\quad ^{\S}$ Princeton University}
\thanks{$^{*}$ Work completed during FieldAI internship. \newline Correspondence: \texttt{isabeliu@mit.edu}}
}

\begin{document}

\maketitle
\thispagestyle{empty}
\pagestyle{empty}

\begin{strip}
    \vspace{-15pt}
    \centering
    \refstepcounter{figure}
    \includegraphics[width=\textwidth]{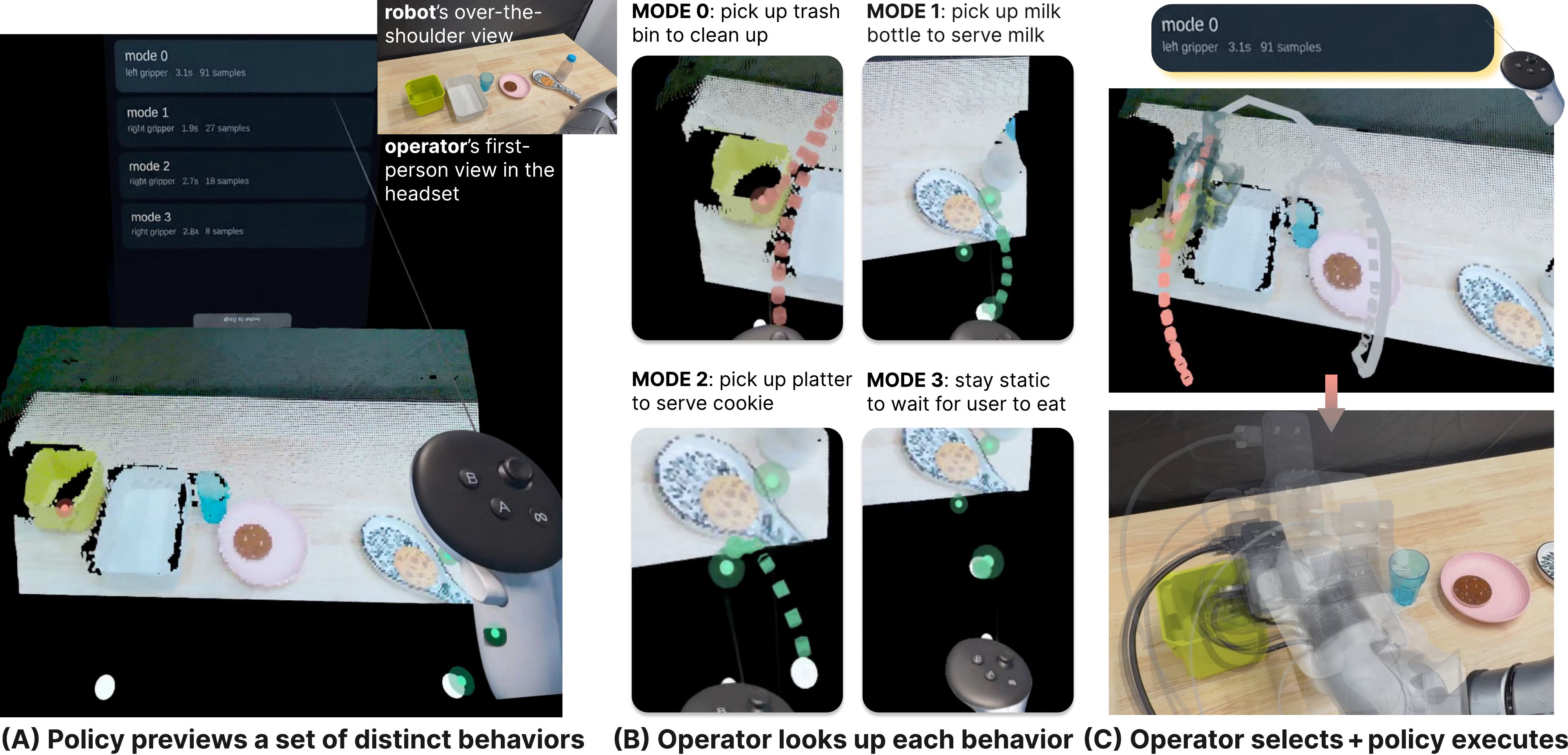}
    \raggedright
    {\footnotesize
    \begin{spacing}{1}
    Fig.~\thefigure. We propose COMPASS, a shared-autonomy system in which the operator provides high-level intent while leaving it to the system to fill in low-level motion. Given any diffusion policy, COMPASS answers ``what can my robot do?'' before asking the operator to choose from the resulting list of meaningful robot action possibilities. To this end, our system introspects the distinct modal behaviors the underlying diffusion policy can perform at the current state and presents a preview (A)\footnotemark. The operator then inspects alternative behaviors in a head-mounted display (B)\footnotemark{} and chooses one for the robot to follow (C)\footnotemark.
    \end{spacing}
    \label{fig:teaser}
    }
\end{strip}
\addtocounter{footnote}{-2}%
\footnotetext{\rule{0pt}{1.5em}To facilitate visual disambiguation, our display shows one sphere for each modal behavior in the preview, which represents an important position along the dominant gripper's future path (red/green for left/right gripper).}%
\stepcounter{footnote}%
\footnotetext{The operator can hover over a sphere to see the gripper's trajectory; it is drawn as dotted when the gripper is open, solid when it's closed.}%
\stepcounter{footnote}%
\footnotetext{The gray trajectory is the updated realtime action chunk.}

\begin{abstract}
Diffusion policies for shared autonomy enable robot operators to communicate their manipulation intent with motion guidance. However, in this established paradigm, information flows only in one direction: \emph{from} the operator \emph{to} the robotic system. The operator's steering signal can be ineffective or accidentally steer the robot out of distribution. In this paper, we aim to invert the flow of information such that the robot communicates its action capabilities to the user first. To this end, we propose COMPASS, a shared-autonomy system which provides \textit{previews} of distinct behaviors the robot can perform in the current context, and subsequently enables the operator to \textit{select} among them to express intent. COMPASS represents a behavior by its \emph{outcome}, the task-relevant configuration it will reach in the near future. COMPASS uncovers the available behavior modes by repelling successive denoising samples from those already found. Throughout, the policy's weights remain unchanged. On three long-horizon bimanual tasks with a Unitree G1 robot, we show that COMPASS follows the operator's intent in more than 80\% of episodes. Compared with policy steering baselines, it doubles success rate while cutting operator interactions from 8--14 to 2--6 inputs and the out-of-distribution rate from 8--34\% to 0--2\%. Compared with alternative sampling and clustering techniques, it uncovers more true and rare modes from the policy, without fabricating spurious ones. These results suggest that shared autonomy benefits from showing the operator what the robot can do before asking what it should do.
\vspace*{-0.5em}
\begin{center}
  \textbf{Project page:} {\fontsize{8}{9.6}\selectfont\url{https://compass-hri.github.io/}}
\end{center}
\end{abstract}

\section{Introduction}
\label{sec:intro}

Shared autonomy~\cite{lin2020shared,losey2018review} enables a human operator and an autonomous agent to jointly control a robotic system.  
A common paradigm in shared autonomy is found in \textit{policy steering}~\cite{janner2022planning,yoneda2023noise,wang2025inference} for diffusion policies \cite{chi2025diffusion},  in which the operator provides motion guidance, such as a waypoint or sketch, that biases the denoising process.
Choosing this guidance requires the operator to anticipate how the policy will respond. 
Guidance outside the policy's learned behaviors may be ineffective or drive it outside its training distribution, where imitation-trained policies can fail~\cite{ross2011reduction,yoneda2023noise}. 
The operator discovers the mismatch only after execution.

This problem is particularly relevant when the policy is \textit{multimodal}\cite{chi2025diffusion,shafiullah2022behavior}: it can produce qualitatively different behaviors at the same state, e.g., reaching for different objects or grasping one from the top or side. The operator needs to indicate a behavior that matches their intent, without knowing which alternatives the policy can produce, thus leaving them to discover the robot capabilities through trial and error.

To address this lack of user awareness of robot capabilities, we argue that effective collaboration requires information to flow in both directions: not only does the robot need to understand what the operator wants to accomplish, but also the operator needs to be made aware of what the robot can do. 
This motivates our goal to augment \textit{feedback} via physical robot motion with \textit{feedforward}~\cite{norman2013design,vermeulen2013crossing} (information about available behaviors and outcomes before acting).

Therefore, we propose a new shared-autonomy system that provides previews of distinct behaviors the robot can perform in the current context, and then enables the operator to communicate intent by selecting among them. The operator chooses a desired outcome without providing reference trajectories. If no previewed behavior matches their intent, the operator recognizes the mismatch before execution.
This problem setup is subject to two key challenges.

First, it becomes necessary for the system to provide a dense, yet highly meaningful visualization to the user that facilitates visual disambiguation between uncovered behaviors at a glance without forcing the user to visually analyze a cluttered scene of overlaid trajectories.
To this end, we define an \textit{outcome} as the task-relevant configuration a behavior reaches at the next decision point that can be previewed, and learn an outcome predictor that extracts a trajectory's outcome at different noise levels.
The use of an outcome-oriented approach also lays the foundation for giving the guidance signal semantic rather than purely geometric meaning.

Second, it becomes necessary to expose the distinct behaviors of a frozen diffusion policy. 
Simply performing repeated sampling at the same state can miss less likely modes. Readily available diffusion guidance techniques for sample repulsion during denoising can encourage diversity~\cite{corso2024particle}, but can produce invalid trajectories~\cite{yu2026guided}.
We propose iterative mode extraction in outcome space, thus diversifying the samples in \textit{what} they achieve and leaving \textit{how} to the policy. 

Figure~\ref{fig:teaser} shows four example outcomes in \texttt{MealAssist}: reach to serve milk or cookie, wait for the user to eat, or pick up the trash bin to clean up. Motions that reach similar configurations count as the same behavior.

Taken together, we introduce \textbf{COMPASS} (\textbf{C}overage of \textbf{O}utcome
\textbf{M}odes for \textbf{P}review And \textbf{S}election in \textbf{S}hared Autonomy). This paper makes three contributions:
\begin{itemize}
    \setlength{\itemsep}{0pt}
    \setlength{\parskip}{0pt}
    \setlength{\parsep}{0pt}
    \setlength{\topsep}{0pt}
    \item \textbf{Shared autonomy with feedforward and feedback.} We formulate shared autonomy as preview and selection: a head-mounted display shows the operator the distinct outcomes available at the next decision point, and the operator selects one for execution.
    \item \textbf{Inference-time mode discovery via iterative outcome-guided coverage.} We introduce an inference-time method that uncovers behavior modes of a frozen diffusion policy. A predictor estimates outcomes from noised trajectories, allowing successive denoising passes to repel samples from previously discovered outcomes while leaving trajectory generation to the policy.
    \item \textbf{Real-robot bimanual evaluation.} We evaluate COMPASS on a Unitree G1 robot in three long-horizon bimanual manipulation environments. COMPASS follows the operator's intent in more than 80\% of episodes, doubles intent realization relative to policy steering baselines, reduces operator interactions from 8--14 to 2--6 inputs and the out-of-distribution rate from 8--34\% to 0--2\%, and uncovers more true modes, including rare ones, than alternative sampling and clustering techniques.
\end{itemize}

Our results suggest that shared autonomy benefits from making the robot's behaviors visible to the operator before asking for their intent.

\section{Related Work}
\label{sec:related-work}

\subsection{Shared autonomy and human-robot interaction}
\label{sec:related-work:HRI}

Shared autonomy interfaces differ in how they divide control between a human operator and an autonomous agent. Low-level interfaces ask the operator to specify motions that the agent follows or modifies~\cite{reddy2018shared,schaff2020residual,yoneda2023noise,mcmahan2024shared,yin2025dexteritygen}, while high-level interfaces assign motion control to the agent and ask the operator for task intent. Prior work represents this intent as a set of candidate goals~\cite{dragan2013policy,javdani2015shared,hauser2013recognition} or through language or learned latent conditioning~\cite{losey2020controlling,karamcheti2021learning,karamcheti2022lila,jeon2020shared}. These interfaces carry intent from the operator to the agent but give the operator no feedforward about the behaviors the agent can perform. 
COMPASS likewise assigns motion control to the agent but also provides feedforward cues to the operator. 
It enables previewing the behaviors it can generate from the current state, allowing the operator to communicate their intent by selecting one. 
Trajectory forecasting also gives advance information, but only estimates a motion already underway, either the robot's current plan~\cite{clever2021assistive} or the operator's ongoing reach~\cite{song2024robot}, which the operator can correct or let continue. 
COMPASS instead previews behaviors before the robot commits to any.

\subsection{Steering generative policies in shared autonomy}
\label{sec:related-work:steering}

COMPASS guides a frozen generative policy without retraining. Inference-time steering methods operate in the same setting, modifying denoising according to an objective expressed as points, sketches~\cite{wang2025inference}, keyframes derived from language~\cite{hao2025disco}, or images of a desired terminal state~\cite{du2026dynaguide}. When the objective does not correspond to a supported behavior, the guidance has little effect or moves the trajectory out of distribution (OOD). 
DynaGuide~\cite{du2026dynaguide} is especially relevant; it scores predicted terminal states, comparing them against images of the desired state that are fixed before sampling. COMPASS instead uses outcomes discovered during sampling as guidance targets; each new outcome repels later samples, yielding a set of distinct behaviors.

\subsection{Mode discovery in generative policies}
\label{sec:related-work:mode-discovery}

COMPASS exposes the modes of a generative policy by diversifying its samples. In image generation, in-batch repulsion diversifies diffusion samples~\cite{corso2024particle,morshed2025diverseflow,jalali2026sparke}, but applying repulsion to robot trajectories can produce invalid motions that require further optimization and fine-tuning~\cite{yu2026guided}. We apply repulsion to predicted outcomes and leave trajectory generation to the frozen policy. Other methods learn a latent variable that indexes a policy's modes~\cite{longhini2026behavioral,wagenmaker2025steering}, building on unsupervised skill discovery~\cite{gregor2016variational,eysenbach2018diversity,sharma2019dynamics}, and these modes serve as inputs to a learning algorithm. Because COMPASS discovers modes for a human operator rather than a learning algorithm, a latent variable is not enough. The operator can only select among behaviors they understand, and their selection must govern the robot's motion until the next decision point. Representing each mode by its outcome meets both requirements: the outcome describes what the behavior achieves, and the selected on-distribution trajectory guides the frozen denoiser toward that outcome during execution.

\section{Problem Formulation}
\label{sec:problem-formulation}

We model an environment as a reward-free Markov decision process $\langle \mathcal{S}, \mathcal{A}, T \rangle$, with continuous states $s \in \mathcal{S}$, actions $a \in \mathcal{A}$, and transitions $T$. We assume a small set of demonstrations $\mathcal{D}$ and a diffusion policy $\pi_\theta(\zeta \mid s)$ pretrained on $\mathcal{D}$ via behavior cloning. $\pi_\theta(\zeta \mid s)$ defines a distribution over action chunks $\zeta = (a^1, \ldots, a^H)$, executed in a receding-horizon fashion. We assume no reward function, goal set, subgoals, or dynamics model, and never retrain or finetune $\pi_\theta$.

Multimodality is a standard assumption for generative policies trained on diverse demonstrations~\cite{chi2025diffusion,shafiullah2022behavior}, and we write it in the latent-variable form common in policy steering and mode discovery~\cite{wagenmaker2025steering,longhini2026behavioral}:
\begin{equation}
\pi_\theta(\zeta \mid s) = \sum_{m} p(m \mid s) \; \pi_\theta(\zeta \mid s, m),
\label{eq:mode-mixture}
\end{equation}
where the latent variable $m$ indexes a distinct continuation of the task that appears in $\mathcal{D}$. The weights $p(m \mid s)$ can be highly unequal.
We consider long-horizon tasks in which several states along an episode admit more than one continuation, and the state does not determine which should follow: food on a plate may be served or discarded at the current scene. The choice is fixed by the operator's \textit{intent}, which we model as a set $g$ of acceptable trajectories, e.g., exactly two milk servings are poured before the table is cleared. The system never observes $g$, and the trajectories it contains may have arbitrarily low probability under $\pi_\theta$. We assume that the operator (i) recognizes an intended behavior when it is displayed, and (ii) prefers sparse, discrete, low-dimensional input, as in the assistive settings that motivate shared autonomy~\cite{losey2018review,javdani2015shared}.

The objective is to produce a trajectory in $g$ while every executed chunk stays within the behaviors the policy learned from $\mathcal{D}$. We measure Success Rate as the fraction of episodes whose trajectory lies in $g$, judged in hindsight by an evaluator who knows the assigned intent and observes the full episode.
Because success is all-or-nothing over a long horizon, we also report a dense counterpart, Intent Progress: the assigned intent factors into verifiable requirements, fixed before the episode runs (e.g., a meal into an ordered sequence of servings), and progress is the fraction of requirements realized as intended. Realization corresponds to full progress. The OOD failure rate counts episodes terminated by an unrecoverable behavior. Among methods with comparable OOD rates, we prefer those that use fewer and lower-dimensional inputs, measured by Operator Interactions, the number of inputs per episode, and by success-conditioned Completion Time.
\begin{figure}[t]
    \centering
    \includegraphics[width=\columnwidth]{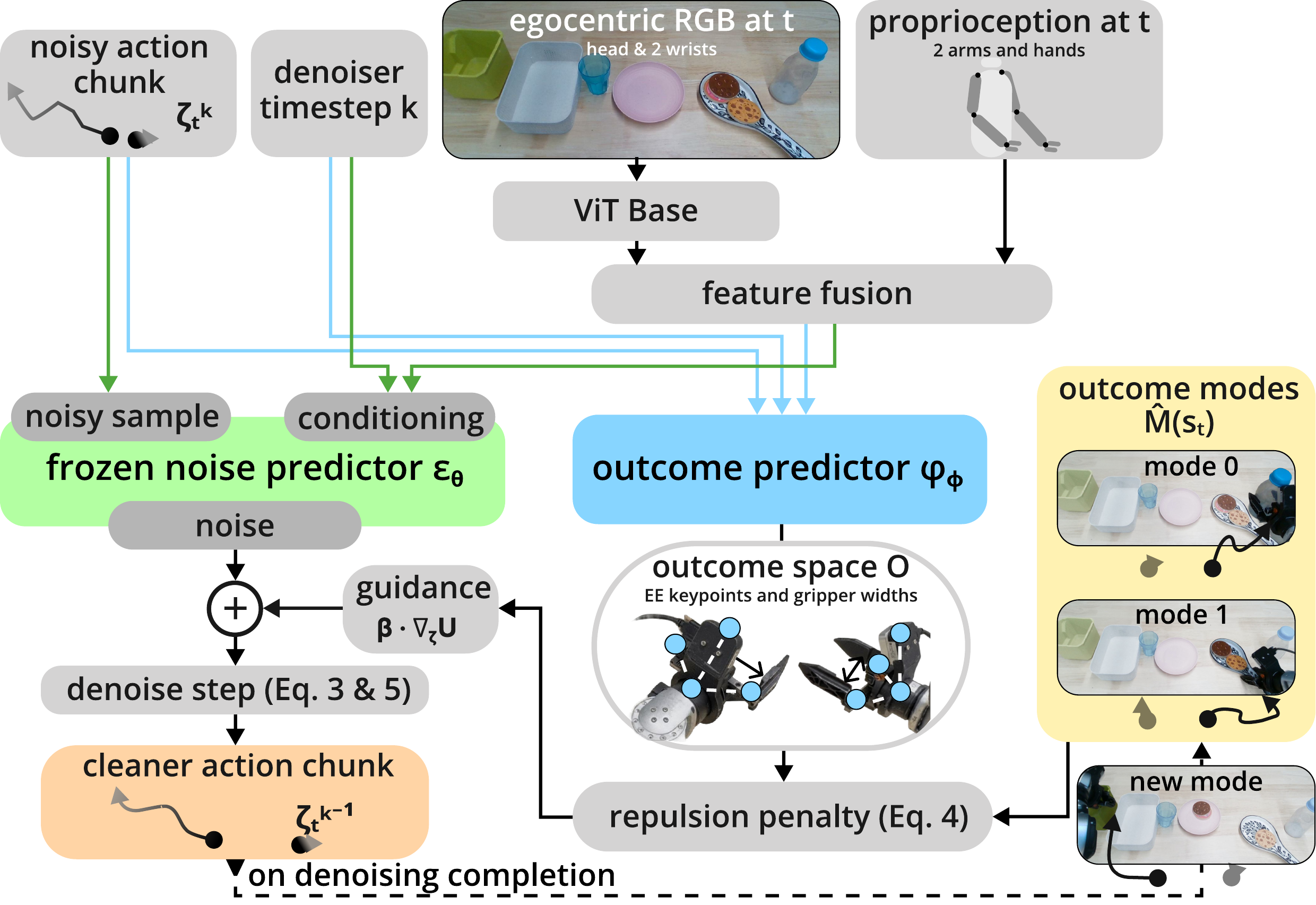}
    \caption{\textbf{COMPASS for one guided denoising pass at a decision point.} Each pass denoises a batch of action chunks in parallel; the figure follows one of them. At timestep $t$ of the task, the frozen policy's noise prediction network $\epsilon_\theta$ and the outcome predictor $\varphi_\phi$ read the same noised chunk $\zeta_t^k$, denoising step $k$, and observation conditioning fused from egocentric RGB and proprioception. Given $\zeta_t^k$, $\varphi_\phi$ predicts the outcome that the action chunk will achieve at the next decision point. Its distance to the existing modes $\hat{\mathcal{M}}(s_t)$ in the outcome space $\mathcal{O}$ defines a repulsion penalty, whose gradient is added to $\epsilon_\theta$ at every denoising step, steering the sample away from $\hat{\mathcal{M}}(s_t)$ while $\pi_\theta$ fills out the motion to get there. Upon completion, the batch's outcomes are pooled with those from previous passes (if any), and re-clustering yields the new $\hat{\mathcal{M}}(s_t)$.}
    \label{fig:method}
\end{figure}

\section{COMPASS: \textbf{C}overage of \textbf{O}utcome \textbf{M}odes for \textbf{P}review \textbf{A}nd \textbf{S}election in \textbf{S}hared-autonomy}
\label{sec:approach}

COMPASS constructs a preview of the latent policy modes in Eq.~\eqref{eq:mode-mixture} at points in time meaningful to the user, which we call \emph{decision points}. It represents each mode by its task-relevant outcome (Section~\ref{sec:approach-decisions}), estimates the available outcomes through repeated guided sampling (Section~\ref{sec:approach-coverage}), and finally executes the operator's choice (Section~\ref{sec:approach-execution}). Throughout, $\pi_\theta$ is used only at inference, adding only one small network and leaving the policy's weights unchanged. Figure~\ref{fig:method} shows one guided denoising pass.

\subsection{Decision Points and Outcomes}
\label{sec:approach-decisions}

We place decision points at boundaries between behavior segments so that the operator can choose how the task continues before the next segment begins. A boundary may admit only one outcome mode. For an action chunk sampled from $\pi_\theta$, let $\tau$ denote the timestep of its next decision point.

We distinguish behaviors by the configurations they reach, using the task-relevant configuration at $\tau$ to represent each chunk. We introduce an \emph{outcome space} $\mathcal{O}$ and a map $f : \mathcal{S} \rightarrow \mathcal{O}$, and define a sample's \emph{outcome} as $o = f(s_\tau) \in \mathcal{O}$. 
A good $f$ separates chunks that differ in what they accomplish and groups those that agree. 
Sampling at $s$ and mapping through $f$ induces a distribution over $\mathcal{O}$. We define the \emph{outcome modes} at $s$, $\mathcal{M}(s) \subset \mathcal{O}$, as the radius-$r$ regions where this distribution concentrates; the resolution $r$ sets the smallest difference at which behaviors count as distinct.

\paragraph{Bimanual instantiation of decision points}
We detect segment boundaries as motion changepoints in sampled action chunks. Changepoint segmentation partitions a trajectory into periods with consistent movement patterns and has been used to discover skills from demonstration data~\cite{niekum2015learning}. Our detector returns $\tau$ before execution begins. Thresholds and segmentations on real episodes are shown in Appendix~\ref{app:decision-details}.

The detector uses two proprioceptive signals. The first is the \emph{inter-hand transform} $T_{LR}(t) = T_L(t)^{-1} T_R(t)$, the pose of the right end-effector in the left end-effector's frame. By thresholding its translational and rotational rates, as well as each arm's velocity, we label every frame \textsc{coupled} when $T_{LR}$ is nearly constant and the hands move rigidly together, such as when closing a box; \textsc{leader--follower} when one arm is nearly still while the other acts; and \textsc{parallel} otherwise. These regimes draw on taxonomies of bimanual action~\cite{krebs2022bimanual,grannen2023stabilize} and cooperative task-space formulations~\cite{chiacchio1996direct,park2015extended}. The second signal is \emph{gripper transitions}, frames at which a gripper crosses its open/close threshold. Decision points are the union of regime transitions and gripper transitions.

\paragraph{Bimanual instantiation of outcomes}
For $f$ we take 
\begin{equation}
f(s) = \big[\, \mathrm{kp}(s), \; w_q \cdot q(s) \,\big],
\label{eq:outcome-map}
\end{equation}
the per-arm end-effector keypoints (the origin and one point along each body axis) and gripper widths (scaled by $w_q$). Position, orientation, and grasp state then admit a single distance. 
The configuration at $\tau$ is read from the sampled chunk, so evaluating $f$ needs no dynamics model or forward simulation. We calibrate $r$ per task on held-out demonstrations (Appendix~\ref{app:guidance-details}) and fix thresholds across environments.

\begin{algorithm}[t]
\small
\setlength{\interspacetitleruled}{0pt}
\setlength{\algomargin}{0.5em}
\DontPrintSemicolon
\SetAlgoLined
\KwIn{state $s$, conditioning $c$, frozen noise predictor $\epsilon_\theta$, outcome predictor $\varphi_\phi$, radius $r$, outcome map $f$, guidance strength $\beta$, batch size $N$, patience $n_p$, maximum passes $P$}
\KwOut{$\hat{\mathcal{M}}(s)$ and corresponding action chunks $\mathcal{C}$}
$\mathcal{P} \leftarrow \emptyset$, $\hat{\mathcal{M}} \leftarrow \emptyset$, $\mathcal{C} \leftarrow \emptyset$, $\mathrm{stale} \leftarrow 0$, $n_{\max} \leftarrow 0$\;
\For{$\ell = 1, \ldots, P$ \textbf{while} $\mathrm{stale} < n_p$}{
  $\zeta_K^{1:N} \sim \mathcal{N}(0, I)$\;
  \For{$k = K, \ldots, 1$}{
    $(\hat{s}, \sigma^2) \leftarrow \varphi_\phi(\zeta_k, k, c)$, \quad $\hat{o} \leftarrow f(\hat{s})$\;
    $U \leftarrow \sum_{m_j \in \hat{\mathcal{M}}} \exp\!\big(-\lVert \hat{o} - m_j \rVert^2 / 2\sigma_{\mathrm{eff}}^2\big)$ \tcp*{\small Eq.~\eqref{eq:repulsion-energy}}
    $\tilde{\epsilon} \leftarrow \epsilon_\theta(\zeta_k, k, c) + \beta \sqrt{1-\bar{\alpha}_k} \tfrac{r^2}{r^2 + \sigma^2} {\operatorname{unit}}(\nabla_{\zeta_k} U)$ \tcp*{\small Eq.~\eqref{eq:repulsion-update}}
    $\zeta_{k-1} \leftarrow \textsc{DenoiseStep}(\zeta_k, \tilde{\epsilon})$ \tcp*{\small Eq.~\eqref{eq:ddpm}}
  }
  \For{$i = 1, \ldots, N$}{
    $\tau_i \leftarrow \textsc{NextDecisionPoint}(\zeta_0^i)$\;
    $\mathcal{P} \leftarrow \mathcal{P} \cup \{(f(s_{\tau_i}), \zeta_0^i)\}$\;
  }
  $(\hat{\mathcal{M}}, \mathcal{C}) \leftarrow \textsc{Modes}(\mathcal{P}; r)$\;
  $\mathrm{stale} \leftarrow \mathrm{stale} + 1$ \textbf{if} $\lvert \hat{\mathcal{M}} \rvert \le n_{\max}$ \textbf{else} $0$\;
  $n_{\max} \leftarrow \max(n_{\max}, \lvert \hat{\mathcal{M}} \rvert)$\;
}
\Return $(\hat{\mathcal{M}}, \mathcal{C})$\;
\caption{Covering outcome modes at a decision point}
\label{alg:coverage}
\end{algorithm}

\subsection{Covering the Outcome Modes}
\label{sec:approach-coverage}
At each decision point, the robot waits at state $s$ while COMPASS constructs a \emph{preview}: a finite set of pairs $\{(m_j, \zeta^j)\}$, where each $m_j \in \hat{\mathcal{M}}(s)$ is a representative outcome and $\zeta^j$ is an action chunk sampled from $\pi_\theta$ that reaches it. The operator selects one pair and the robot executes its chunk.

Unguided sampling from $s$ favors modes with high $p(m \mid s)$ and can miss rare outcomes, so a preview built from such samples can omit the operator's intended behavior even when the policy can perform it (Appendix~\ref{app:coverage} measures this). We therefore seek samples whose outcomes fall outside the modes already in $\hat{\mathcal{M}}(s)$. This requires estimating which modes the available samples represent and guiding new samples toward other outcomes. Each sampling pass updates the mode estimate that guides the next.

\paragraph{Mode estimation}
For each chunk sampled at $s$, we locate its next decision point $\tau_i$ and record its outcome $f(s_{\tau_i})$. We store each outcome with its action chunk in a pool $\mathcal{P}$. We cluster the outcomes at resolution $r$ and represent each cluster by the sampled outcome nearest its centroid (Appendix~\ref{app:guidance-details}). These representatives form the estimated mode set $\hat{\mathcal{M}}(s)$. Mode extraction also returns the corresponding chunks $\mathcal{C}$, paired with their representatives for preview and execution. The preview is the pairing of the two.

\paragraph{Outcome-space repulsion}
Given $\hat{\mathcal{M}}(s)$, we seek action chunks whose outcomes differ from the represented modes. We encourage this through \emph{outcome-space repulsion}, a penalty for predicted outcomes near the representatives. The penalty guides the policy's iterative denoising process~\cite{ho2020denoising,chi2025diffusion}. The unguided policy starts from $\zeta_K \sim \mathcal{N}(0, I)$ and applies the following update for $k = K, \ldots, 1$:
\begin{equation}
\zeta_{k-1} = \alpha_k \big( \zeta_k - \gamma_k \, \epsilon_\theta(\zeta_k, k, c) \big) + \sigma_k \eta, \quad \eta \sim \mathcal{N}(0, I),
\label{eq:ddpm}
\end{equation}
where $\epsilon_\theta$ is the policy's noise-prediction network, $c$ its observation conditioning, and $\alpha_k, \gamma_k, \sigma_k$ come from the noise schedule. Guidance modifies the noise prediction using the gradient of a differentiable penalty~\cite{dhariwal2021diffusion,janner2022planning}.

To evaluate our penalty during denoising, we need to predict a chunk's outcome at its next decision point while the chunk is still noisy. We train an \emph{outcome predictor} $\varphi_\phi(\zeta_k, k, c)$ that maps a partially denoised chunk to the configuration $\hat{s}$ it will reach at that point, together with a scalar variance $\sigma^2$ in the units of $\mathcal{O}$. The predicted outcome is $\hat{o} = f(\hat{s})$: the configuration is a well-conditioned regression target for the network, and mapping it through $f$ keeps the penalty in the metric that defines the modes. We define the repulsion penalty as
\begin{equation}
U(\zeta_k) = \sum_{m_j \in \hat{\mathcal{M}}(s)} \exp\!\left( -\frac{\lVert \hat{o} - m_j \rVert^2}{2 \sigma_{\mathrm{eff}}^2} \right), \quad
\sigma_{\mathrm{eff}}^2 = r^2 + \sigma^2.
\label{eq:repulsion-energy}
\end{equation}
Each term is largest when the predicted outcome coincides with a representative $m_j$ and decreases with distance. At every denoising step, we replace $\epsilon_\theta$ in Eq.~\eqref{eq:ddpm} with
\begin{equation}
\tilde{\epsilon} = \epsilon_\theta(\zeta_k, k, c) \;+\; \beta \sqrt{1 - \bar{\alpha}_k} \; \frac{r^2}{r^2 + \sigma^2} \; \operatorname{unit}(\nabla_{\zeta_k} U).
\label{eq:repulsion-update}
\end{equation}
Here, $\operatorname{unit}(g) = g/\lVert g \rVert$ for $g \ne 0$ and $\operatorname{unit}(0) = 0$. Guidance vanishes when the mode set is empty or the penalty gradient is zero. The coefficient $\beta$ controls guidance strength (sensitivity in Appendix~\ref{app:ablations}), and $\bar{\alpha}_k$ is the cumulative signal coefficient of the noise schedule. Since Eq.~\eqref{eq:ddpm} subtracts the noise prediction, this correction moves the sample toward lower $U$. Larger predicted variance widens the penalty around each mode and reduces the guidance strength through the factor $r^2/(r^2 + \sigma^2)$. Appendix~\ref{app:window} further identifies the denoising steps where guidance is most effective, when $\varphi_\phi$ is already accurate while the policy has not yet committed to a mode.

Because $\varphi_\phi$ reads $\zeta_k$ directly, $\nabla_{\zeta_k} U$ requires differentiating only the predictor and $f$. We hold $\sigma^2$ fixed when differentiating, so the predicted variance rescales the penalty but contributes no gradient of its own; Appendix~\ref{app:ablations} ablates both uses of $\sigma^2$. Predicting from the policy's one-step clean estimate $\hat{\zeta}_0$ simplifies regression but can yield updates that increase $U$ (Section~\ref{sec:experiments}).

The predictor is a small transformer over a readout token, an observation token, and a chunk token produced by a temporal convolution. The diffusion step $k$ conditions the transformer through adaptive layer normalization with zero initialization (AdaLN-Zero)~\cite{peebles2023scalable}. We train on demonstration chunks from $\mathcal{D}$, noised with the policy's schedule and labeled with their outcomes at the next decision point. The loss is a variance-weighted negative log-likelihood ($\beta$-NLL)~\cite{seitzer2022pitfalls}. Appendix~\ref{app:predictor-details} gives further details on the architecture, training data, and loss.

\paragraph{Sequential sampling}
We combine mode estimation and repulsion across successive sampling passes. The representatives used for repulsion come from fully denoised chunks. Our outcome map distinguishes behaviors as finely as two grasps at different points on the same object, and these distinctions are difficult to resolve between samples whose outcomes are still changing during denoising. Repelling such samples from one another can yield suboptimal behaviors (see results in Section~\ref{sec:exp-q2}). We therefore hold $\hat{\mathcal{M}}(s)$ fixed throughout each pass and update it only after the samples are fully denoised.

Algorithm~\ref{alg:coverage} begins with an unguided batch of $N$ action chunks from $\pi_\theta$. We collect the outcome--chunk pairs in $\mathcal{P}$ and estimate $\hat{\mathcal{M}}(s)$. Each subsequent pass draws $N$ chunks using the repulsion update in Eq.~\eqref{eq:repulsion-update}. We add the new pairs to $\mathcal{P}$ and re-estimate the modes from the expanded pool. The loop stops after $n_p$ consecutive passes leave the mode count unchanged, or after $P$ passes in total. Some outcome modes may remain unsampled. In our experiments, sampling adds under two seconds per decision point, while the operator can inspect the scene.

\begin{figure*}[htbp]
    \centering
    \includegraphics[width=\textwidth]{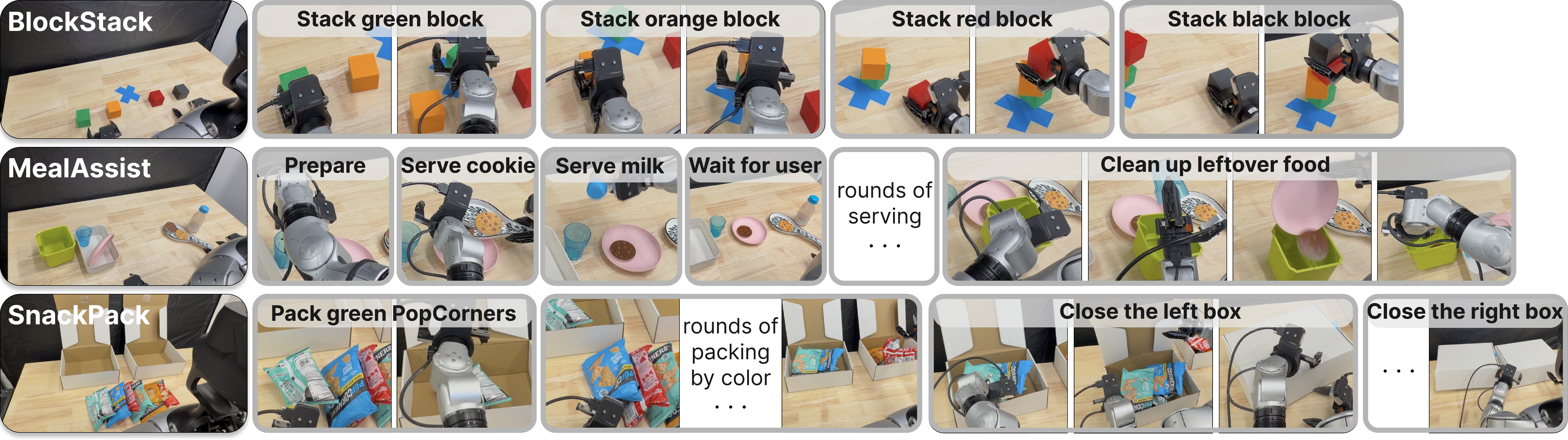}
    \vspace{-20pt}
    \caption{\texttt{BlockStack}, \texttt{MealAssist}, and \texttt{SnackPack} environments, with snapshots from tasks shown in chronological order from left to right. The sequence of subtasks is fixed by the operator before an episode starts. At run time, COMPASS segments an action chunk to recover those subtasks, with decision points identified in between (Appendix~\ref{app:decision-details}). An episode is a success when all subtasks are completed in order.}
    \label{fig:environments}
\end{figure*}

\subsection{Preview, Selection, and Mode-Consistent Execution}
\label{sec:approach-execution}

Once sampling terminates, COMPASS displays the entries of $\hat{\mathcal{M}}(s)$ in the operator's headset. Each entry shows an outcome and the path of its associated action chunk. The operator's selection supplies the chunk to execute and is the only input required at that decision point.

The selection must persist through replanning. The robot executes only the first $n_a$ actions of the selected chunk before replanning from an updated observation (Appendix~\ref{app:policy-details}). The state reached after this short prefix may still admit several outcomes. An unguided sample from $\pi_\theta$ can therefore return to a dominant mode even when the operator selected another outcome.

To preserve the selection, we retain the unexecuted portion of the selected policy sample as a reference for subsequent replans. We bias each new chunk toward this reference using a trajectory-space guide. Its weight decays along the prediction horizon, favoring agreement on near-term actions. We remove the guide when the reference is exhausted or the next decision point is reached. At the next decision point, COMPASS builds a preview from the new state and requests another selection.

\begin{table}[!t]
\centering
\footnotesize
\setlength{\tabcolsep}{3pt}
\begin{tabular}{@{}lccccc@{}}
\toprule
Method & SR$\uparrow$ & Time (s)$\downarrow$ & IP$\uparrow$ & OI$\downarrow$ & OOD$\downarrow$ \\
\midrule
\textbf{COMPASS (ours)} & \textbf{82\%}\,{\tiny$\pm$5} & 40.2\,{\tiny$\pm$2.1} & \textbf{0.95}\,{\tiny$\pm$.13} & 2.2\,{\tiny$\pm$0.7} & 0\%\,{\tiny$\pm$0} \\
\midrule
ITPS (point)  & 48\%\,{\tiny$\pm$7} & 43.9\,{\tiny$\pm$2.3} & 0.81\,{\tiny$\pm$.25} & 8.4\,{\tiny$\pm$2.0} & 8\%\,{\tiny$\pm$4} \\
ITPS (partial traj.)  & 6\%\,{\tiny$\pm$3}  & 47.9\,{\tiny$\pm$11.5} & 0.72\,{\tiny$\pm$.23} & 9.4\,{\tiny$\pm$2.9} & 14\%\,{\tiny$\pm$5} \\
\midrule
i.i.d. (traj.\ metric)   & 16\%\,{\tiny$\pm$5} & 39.1\,{\tiny$\pm$2.0} & 0.62\,{\tiny$\pm$.28} & 0.9\,{\tiny$\pm$0.9} & 0\%\,{\tiny$\pm$0} \\
i.i.d. (outcome metric) & 20\%\,{\tiny$\pm$6} & 40.7\,{\tiny$\pm$2.9} & 0.65\,{\tiny$\pm$.27} & 0.8\,{\tiny$\pm$0.8} & 0\%\,{\tiny$\pm$0} \\
PG (output space)      & 42\%\,{\tiny$\pm$7} & 41.0\,{\tiny$\pm$4.4} & 0.79\,{\tiny$\pm$.25} & 1.6\,{\tiny$\pm$1.0} & 0\%\,{\tiny$\pm$0} \\
PG (EE positions)          & 48\%\,{\tiny$\pm$7} & 39.6\,{\tiny$\pm$2.5} & 0.79\,{\tiny$\pm$.25} & 1.6\,{\tiny$\pm$1.0} & 0\%\,{\tiny$\pm$0} \\
\midrule
Base (no input) & 6\%\,{\tiny$\pm$3} & 37.4\,{\tiny$\pm$3.1} & 0.57\,{\tiny$\pm$.23} & --- & 0\%\,{\tiny$\pm$0} \\
\bottomrule
\end{tabular}
\caption{\texttt{BlockStack}, 50 trials per method, 80-second limit.}
\label{tab:b1}
\end{table}

\begin{table}[!t]
\centering
\footnotesize
\setlength{\tabcolsep}{3pt}
\begin{tabular}{@{}lccccc@{}}
\toprule
Method & SR$\uparrow$ & Time (s)$\downarrow$ & IP$\uparrow$ & OI$\downarrow$ & OOD$\downarrow$ \\
\midrule
\textbf{COMPASS (ours)} & \textbf{84\%}\,{\tiny$\pm$5} & 189\,{\tiny$\pm$43} & \textbf{0.98}\,{\tiny$\pm$.09} & 5.2\,{\tiny$\pm$1.4} & 2\%\,{\tiny$\pm$2} \\
\midrule
ITPS (point)  & 26\%\,{\tiny$\pm$6} & 245\,{\tiny$\pm$71} & 0.69\,{\tiny$\pm$.32} & 10.6\,{\tiny$\pm$6.1} & 28\%\,{\tiny$\pm$6} \\
ITPS (partial traj.)  & 44\%\,{\tiny$\pm$7} & 203\,{\tiny$\pm$57} & 0.70\,{\tiny$\pm$.36} & 11.5\,{\tiny$\pm$6.5} & 30\%\,{\tiny$\pm$6} \\
\midrule
i.i.d. (traj.\ metric)   & 0\%\,{\tiny$\pm$0}                & --- & 0.59\,{\tiny$\pm$.27} & 1.9\,{\tiny$\pm$1.1} & 2\%\,{\tiny$\pm$2} \\
i.i.d. (outcome metric) & 6\%\,{\tiny$\pm$3} & 197\,{\tiny$\pm$51} & 0.66\,{\tiny$\pm$.24} & 2.0\,{\tiny$\pm$1.3} & 0\%\,{\tiny$\pm$0} \\
PG (output space)      & 34\%\,{\tiny$\pm$7} & 171\,{\tiny$\pm$43} & 0.75\,{\tiny$\pm$.29} & 2.1\,{\tiny$\pm$1.0} & 8\%\,{\tiny$\pm$4} \\
PG (EE positions)          & 50\%\,{\tiny$\pm$7} & 177\,{\tiny$\pm$29} & 0.78\,{\tiny$\pm$.30} & 2.2\,{\tiny$\pm$1.1} & 4\%\,{\tiny$\pm$3} \\
\midrule
Base (no input) & 0\%\,{\tiny$\pm$0} & --- & 0.51\,{\tiny$\pm$.24} & --- & 2\%\,{\tiny$\pm$2} \\
\bottomrule
\end{tabular}
\caption{\texttt{MealAssist}, 50 trials per method, 300-second limit.}
\label{tab:b2}
\end{table}

\begin{table}[!t]
\centering
\footnotesize
\setlength{\tabcolsep}{3pt}
\begin{tabular}{@{}lccccc@{}}
\toprule
Method & SR$\uparrow$ & Time (s)$\downarrow$ & IP$\uparrow$ & OI$\downarrow$ & OOD$\downarrow$ \\
\midrule
\textbf{COMPASS (ours)} & \textbf{88\%}\,{\tiny$\pm$5} & 110\,{\tiny$\pm$9} & \textbf{0.98}\,{\tiny$\pm$.05} & 6.4\,{\tiny$\pm$1.3} & 2\%\,{\tiny$\pm$2} \\
\midrule
ITPS (point)  & 26\%\,{\tiny$\pm$6} & 144\,{\tiny$\pm$17} & 0.80\,{\tiny$\pm$.15} & 13.3\,{\tiny$\pm$3.8} & 34\%\,{\tiny$\pm$7} \\
ITPS (partial traj.)  & 36\%\,{\tiny$\pm$7} & 143\,{\tiny$\pm$17} & 0.83\,{\tiny$\pm$.16} & 14.1\,{\tiny$\pm$3.3} & 14\%\,{\tiny$\pm$5} \\
\midrule
i.i.d. (traj.\ metric)   & 18\%\,{\tiny$\pm$6}  & 132\,{\tiny$\pm$13} & 0.75\,{\tiny$\pm$.19} & 2.0\,{\tiny$\pm$1.8} & 2\%\,{\tiny$\pm$2} \\
i.i.d. (outcome metric) & 26\%\,{\tiny$\pm$6}  & 129\,{\tiny$\pm$16} & 0.80\,{\tiny$\pm$.18} & 2.2\,{\tiny$\pm$2.0} & 2\%\,{\tiny$\pm$2} \\
PG (output space)      & 22\%\,{\tiny$\pm$6}  & 123\,{\tiny$\pm$14} & 0.80\,{\tiny$\pm$.16} & 3.2\,{\tiny$\pm$1.7} & 6\%\,{\tiny$\pm$3} \\
PG (EE positions)          & 48\%\,{\tiny$\pm$7} & 123\,{\tiny$\pm$11} & 0.87\,{\tiny$\pm$.14} & 4.6\,{\tiny$\pm$1.7} & 2\%\,{\tiny$\pm$2} \\
\midrule
Base (no input) & 0\%\,{\tiny$\pm$0} & --- & 0.59\,{\tiny$\pm$.18} & --- & 2\%\,{\tiny$\pm$2} \\
\bottomrule
\end{tabular}
\caption{\texttt{SnackPack}, 50 trials per method, 200-second limit.}
\label{tab:b3}
\end{table}

\section{Experiments}
\label{sec:experiments}

Section~\ref{sec:intro} argued for operator-facing \emph{feedforward}: showing what the robot can do before asking what it should do.
We evaluate this claim through two questions. \textbf{Q1.} How well does preview and selection realize the operator's intent, compared with steering interfaces that provide feedback alone? \textbf{Q2.} How faithfully do the recovered modes, $\hat{\mathcal{M}}(s)$, reflect what the policy can do at $s$, and which design choices make it faithful?

\subsection{Setup}
\label{sec:exp-setup}

\paragraph{Robot and interface}
All experiments run on a Unitree G1 humanoid with two Dex-1 parallel-jaw grippers. All methods use the same headset and the same tracked controllers. See Section~\ref{sec:exp-vr} for deployment details.

\paragraph{Environments}
We evaluate on three long-horizon bimanual tasks (Figure~\ref{fig:environments}), with one diffusion policy per task, each pretrained on 50 demonstrations (Appendix~\ref{app:policy-details}). \texttt{BlockStack} builds a tower of four colored blocks in an assigned order; each subtask picks one of the remaining blocks and places it on the stack. \texttt{MealAssist} consists of three phases: putting out kitchenware, serving food, and cleaning up leftovers. \texttt{SnackPack} sorts deformable snack bags by flavor or by color into two boxes and closes the boxes. All three tasks require the operator to indicate an intent $g$ for the policy to follow, e.g., a block-stacking order, a food-serving sequence, a flavor- or color-to-box map. Such intent is not inferable from the scene, and an unassisted policy realizes it in at most $6\%$ of episodes (Base rows, Tables~\ref{tab:b1}--\ref{tab:b3}).

\paragraph{Baselines}
All baselines are run with the same frozen policies. We tune each baseline's free parameters by grid search on held-out states and report the configuration maximizing its own success rate (Appendix~\ref{app:baseline-details}). The baselines fall into two families. Inference-time Policy Steering (\textbf{ITPS}~\cite{wang2025inference}), with point and partial-trajectory input, is the competing interaction paradigm. We extend ITPS to bimanual control and tune its guidance coefficient to reduce OOD failures before evaluation (Appendix~\ref{app:baseline-details}).
The remaining methods share COMPASS's interaction paradigm of mode preview and selection, but differ in how they sample and cluster. The \textbf{i.i.d.\ sampling} (with HDBSCAN~\cite{mcinnes2017hdbscan}) baselines remove guided sampling and cluster under a trajectory metric or our outcome metric, isolating the contribution of the outcome metric. \textbf{Particle guidance} replaces sequential repulsion with in-batch repulsion, in the policy's raw output space or between end-effector positions, the action-chunk analogue of pixel and learned feature spaces~\cite{corso2024particle}; the outcome metric is used for clustering in these baselines, which performs empirically better. \textbf{Base} runs the frozen policy without operator input.

\paragraph{Metrics}
Tables~\ref{tab:b1}--\ref{tab:b3} report the measures defined in Section~\ref{sec:problem-formulation}, \emph{success rate} (SR), its dense counterpart \emph{intent progress} (IP), \emph{operator interactions} (OI), success-conditioned \emph{completion time}, and \emph{OOD}, the fraction of episodes terminated by an unrecoverable behavior outside the policy's distribution. Scoring uses only the episode recording and the assigned intent, applied identically to every method. Section~\ref{sec:exp-q2} adds three measures on the exposed mode sets: \emph{valid modes}, the number of distinct executable behaviors offered; \emph{rare-mode recall}, the fraction of low-frequency modes the set contains; and \emph{spurious modes}, predictions that human annotators judge to misread the scene. All table entries are means over 50 trials. SR and OOD report binomial standard errors. Time, IP, and OI report standard deviations.

\begin{figure}[t]
    \centering
    \includegraphics[width=0.92\columnwidth]{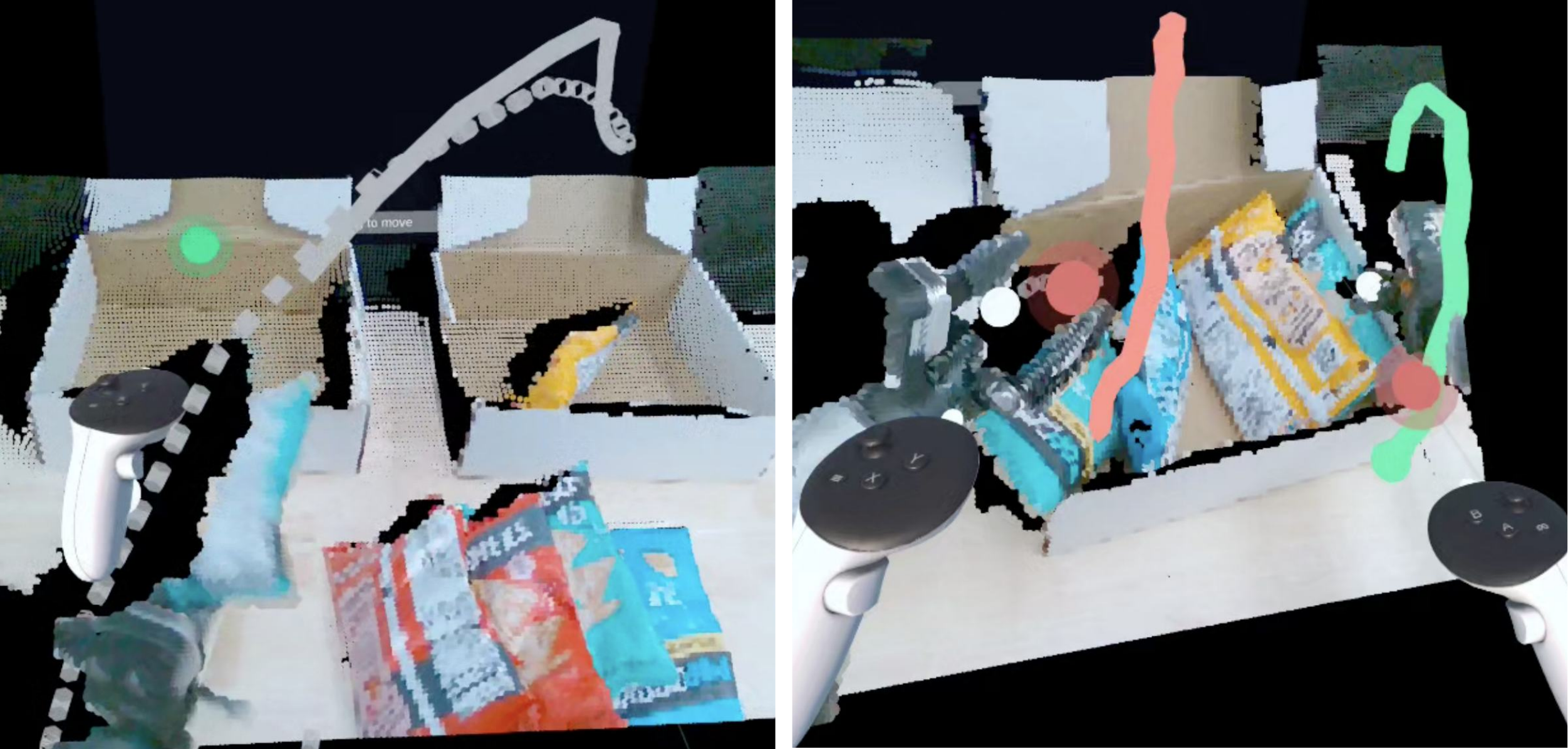}
    \vspace{-7pt}
    \caption{Two ways steering fails. Bimanual green/red dots indicate when the guidance is active/expired. (a) The guidance is satisfied and the intent is not: the policy passes through the operator's point and continues to the wrong outcome. (b) The drawn motion matches no learned behavior. Following it carries the robot into states the policy was not trained on, where its predicted actions collapse toward zero and the arm stalls, jittering in place.}
    \label{fig:q1-qual}
\end{figure}

\subsection{Q1: Realizing Intent Through Preview and Selection}
\label{sec:exp-q1}
 
Tables~\ref{tab:b1}--\ref{tab:b3} answer Q1. In every environment, COMPASS realizes the assigned intent in over 80\% of episodes, doubling the success rate of the strongest baselines, PG (EE positions) and ITPS (partial trajectory); intent progress above 0.95 shows that even the failing episodes realize most of the intent. Operator interaction with COMPASS is close to one input per decision point. The number of operator interactions alone does not predict performance: the preview baselines record fewer inputs yet succeed less often, because their discovered mode sets are small and often omit the modes consistent with $g$. Completion times are similar across most methods; policy steering takes longer because the operator keeps issuing corrections.

Steering fails because of what it asks for: the operator provides motion guidance to express their intent by trial and error, since ITPS visualizes only the chunk about to be executed, not what the policy can do. Figure~\ref{fig:q1-qual} shows two resulting failures. First, the guidance is satisfied but the intent is not: a point meant for the left box also lies on a trajectory toward the right box, and the policy passes through it to the wrong box; a constraint on a path does not dictate where it ends. Second, when the drawn motion matches none of the learned behaviors, which is easy since the same outcome can be reached by very different motions, guidance pulls the chunk off the policy's manifold. On the tasks with more intricate motions, \texttt{MealAssist} and \texttt{SnackPack}, this drives the steering baselines OOD in 14--34\% of episodes.
 
Preview helps avoid most OOD failures, since the operator does not author a target: every offered behavior is a sample the policy produced. But such failures can still take place depending on how a method perturbs samples during the denoising process. Particle guidance's in-batch repulsion of raw action vectors can yield trajectories that violate physical constraints, and moving the repulsion to end-effector positions halves the OOD rate on \texttt{MealAssist} and \texttt{SnackPack}. COMPASS constrains only the outcome and leaves the motion to the denoiser. At the guidance strength we use, OOD stays at most $2\%$ (1/50 episodes).

The main failure case of COMPASS is when none of the previewed outcomes accords with intent $g$. Some can be recovered at subsequent decision points, e.g., the operator can put down the milk bottle at the next decision point instead of pouring to execute another subtask first. In general, the quality of outcome modes in preview is important for task success, which Section~\ref{sec:exp-q2} measures directly.

\begin{table}[t]
\centering
\small
\setlength{\tabcolsep}{5pt}
\begin{tabular}{lccc}
\toprule
Method & Valid modes$\uparrow$ & Rare recall$\uparrow$ & Spurious$\downarrow$ \\
\midrule
i.i.d. (traj.\ metric)    & 1.4\,{\tiny$\pm$.04} & 0.02\,{\tiny$\pm$.01} & 0.0\,{\tiny$\pm$.00} \\
i.i.d. (outcome metric)   & 1.9\,{\tiny$\pm$.06} & 0.06\,{\tiny$\pm$.02} & 0.1\,{\tiny$\pm$.02} \\
PG (output space)         & 2.8\,{\tiny$\pm$.08} & 0.31\,{\tiny$\pm$.03} & 2.7\,{\tiny$\pm$.10} \\
PG (EE positions)         & 3.1\,{\tiny$\pm$.07} & 0.38\,{\tiny$\pm$.03} & 1.2\,{\tiny$\pm$.07} \\
\textbf{COMPASS (ours)}   & \textbf{4.6}\,{\tiny$\pm$.07} & \textbf{0.72}\,{\tiny$\pm$.03} & 0.4\,{\tiny$\pm$.04} \\
\bottomrule
\end{tabular}
\caption{At rich \texttt{MealAssist} decision points, COMPASS achieves the highest valid-mode count and rare-mode recall with few spurious ones. Means $\pm$ standard errors over 187 decision points.}
\label{tab:modes}
\end{table}

\begin{table}[t]
\centering
\small
\setlength{\tabcolsep}{5pt}
\begin{tabular}{lccc}
\toprule
Predictor input & Valid modes$\uparrow$ & Rare recall$\uparrow$ & Spurious$\downarrow$ \\
\midrule
$\hat{\zeta}_0$ (Tweedie estimate) & 2.9\,{\tiny$\pm$.08} & 0.34\,{\tiny$\pm$.03} & 0.3\,{\tiny$\pm$.04} \\
$\zeta_k$ (ours) & \textbf{4.6}\,{\tiny$\pm$.07} & \textbf{0.72}\,{\tiny$\pm$.03} & 0.4\,{\tiny$\pm$.04} \\
\bottomrule
\end{tabular}
\caption{Predicting outcomes from the one-step clean estimate $\hat{\zeta}_0$ instead of the noised chunk $\zeta_k$ discovers fewer valid modes, on \texttt{MealAssist}. Means $\pm$ standard errors over 187 decision points.}
\label{tab:tweedie}
\end{table}

\subsection{Q2: Faithfulness of the Exposed Modes}
\label{sec:exp-q2}
 
Methods that share mode preview and selection differ in the quantity and quality of outcome modes they offer to the operator. We annotate the \texttt{MealAssist} decision points at which kitchenware is out and food supplies remain, one of the richest branches in our tasks. There, the operator may serve milk or cookies, wait for the user, or clear leftovers. At each such state from 50 episode recordings, an annotator labels the behaviors that the policy presented to the operator, the rare ones (by the number of samples landing in each mode), and the spurious ones (e.g., reaching toward a table already cleared). Table~\ref{tab:modes} scores each method against these annotations. Each baseline draws 128 samples per decision point. COMPASS draws passes of 24 and stops early, so it uses fewer samples (Appendix~\ref{app:baseline-details}). A mode counts as rare if it holds less than 10\% of a method's samples at that state.
 
Tables~\ref{tab:b2} and \ref{tab:modes} show that both the sampler and the space in which repulsion acts matter for the quality of the offered modes. Under i.i.d.\ sampling, changing only the clustering metric from trajectory to outcome adds few valid modes, since a clustering metric cannot expose a behavior that sampling never drew. Changing only the sampler raises the valid-mode count and success from $0$--$6\%$ to $34$--$50\%$, but a bigger mode set is not necessarily better: particle guidance recalls few rare modes and fabricates spurious ones, especially when it repels raw actions directly. COMPASS combines both factors and achieves the highest recall with almost no spurious mode. Rare-mode recall is important to Q1 as well, since an operator cannot select what is never shown. Appendix~\ref{app:coverage} confirms these findings against ground truth modes on BlockStack, where the four modes are known and no annotator is needed.

Qualitatively speaking, two insights stood out.
\paragraph{Outcomes must be predicted from the noised chunk}
COMPASS predicts a sample's outcome from $\zeta_k$, so $\nabla_{\zeta_k} U$ does not flow through the denoiser. Predicting the outcome from the one-step clean estimate $\hat{\zeta}_0$ is an easier regression problem, but $\hat{\zeta}_0$ is a function of $\zeta_k$ through $\epsilon_\theta$, and backpropagating through $\epsilon_\theta$ is computationally expensive. Additionally, to provide useful guidance, the gradient must be smooth, which is rarely true for the denoiser. Treating $\epsilon_\theta$ as a constant instead drops the need to backpropagate through the denoising network, but we observe steps where the denoiser's response is strong enough that $\zeta_k \mapsto \hat{\zeta}_0$ reverses orientation. Predicting from $\hat{\zeta}_0$ drops valid modes from 4.6 to 2.9 and rare recall from 0.72 to 0.34 (Table~\ref{tab:tweedie}). Appendix~\ref{app:window} shows that $\zeta_k$ carries enough information for this prediction well before the policy commits to a dominant mode.

\paragraph{Outcome-space repulsion needs clean targets}
\begin{wrapfigure}{r}{0.46\columnwidth}
    \vspace{-\intextsep}
    \centering    
    \includegraphics[width=0.45\columnwidth]{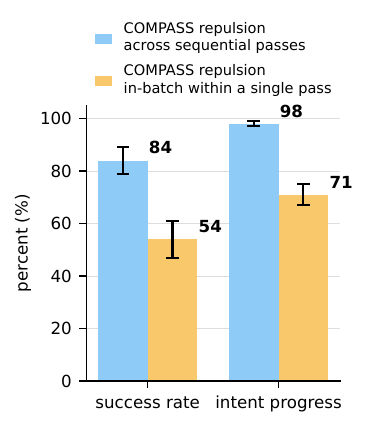}
    \vspace{-22pt}
    \caption{Repulsion against clean samples across passes versus noisy in-batch samples in one pass, on \texttt{MealAssist}.}
    \label{fig:q3-bars}
    \vspace{-12pt}
\end{wrapfigure}
{%
COMPASS repels across passes against committed modes, not within a single pass. In-batch co-samples repel each other while their outcomes are not yet decided (Section~\ref{sec:approach-coverage}), which is unreliable because the outcome map encodes distinctions as fine as a grasp point. Figure~\ref{fig:q3-bars} isolates this factor, replacing sequential passes with a single pass of in-batch repulsion over predicted outcomes at a matched sample budget (96 action chunks, see deployment budget of Table~\ref{tab:hparams}). Success rate falls by 30 points and intent progress by 27, while saving 0.5 seconds per decision point.
\par}

Appendix~\ref{app:ablations} reports further ablations and sweeps of the guidance strength $\beta$, the mode radius $r$, the particles per pass $N$, and the number of passes.

\subsection{Deployment as a VR Application}
\label{sec:exp-vr}
To test COMPASS in a deployable form, we built a headset application that renders its feedforward cues in stereoscopic, free-viewpoint VR in real time. The app runs on a Meta Quest 3, is built with Unity 6, and communicates with the model server over WiFi. At 20\,Hz, we stream RGBD images from the robot's downward-facing head camera to the headset, unproject the depth into a point cloud, and anchor it in the headset's world space, while the server runs COMPASS on the time-synchronized observations. At each decision point (Section~\ref{sec:approach-execution}), the app displays the discovered modes. Each mode appears as a sphere anchored at the end-effector position of its outcome. Hovering plays the mode's motion, and selecting it commands the robot. The operator completes a long-horizon task with a few taps, one per decision point.
\section{Conclusion and Future Work}

We present COMPASS, a shared-autonomy system that provides the operator with feedforward: before asking what the robot should do, it shows what the robot can do. COMPASS discovers decision points in a frozen diffusion policy's own motion, represents each behavior by its outcome at the next decision point, and uncovers candidate behaviors through denoising passes guided by repulsion from outcomes already found. Across three long-horizon bimanual tasks, COMPASS follows the operator's intent in more than $80\%$ of episodes, at roughly one input per decision point. Compared to policy steering baselines, it doubles success rate at a fraction of operator interactions, with a near-zero OOD rate.

One limitation of COMPASS is that it previews what the policy can do, but when no learned behavior comes close to the operator's intent, direct motion guidance is necessary. Future work could consider using the preview to validate what the policy \textit{cannot} do and shift control authority to the operator. A second limitation is that the segmentation criterion and the outcome map are manually specified, tying the instantiation to one embodiment; learning them from data is a natural next step. Lastly, it would be interesting to incorporate language: modes can be described in words, and a stated intent can be resolved against them.

\newpage
\bibliographystyle{IEEEtran}
\bibliography{references}

\begin{thebibliography}{10}
\providecommand{\url}[1]{#1}
\csname url@samestyle\endcsname
\providecommand{\newblock}{\relax}
\providecommand{\bibinfo}[2]{#2}
\providecommand{\BIBentrySTDinterwordspacing}{\spaceskip=0pt\relax}
\providecommand{\BIBentryALTinterwordstretchfactor}{4}
\providecommand{\BIBentryALTinterwordspacing}{\spaceskip=\fontdimen2\font plus
\BIBentryALTinterwordstretchfactor\fontdimen3\font minus \fontdimen4\font\relax}
\providecommand{\BIBforeignlanguage}[2]{{%
\expandafter\ifx\csname l@#1\endcsname\relax
\typeout{** WARNING: IEEEtran.bst: No hyphenation pattern has been}%
\typeout{** loaded for the language `#1'. Using the pattern for}%
\typeout{** the default language instead.}%
\else
\language=\csname l@#1\endcsname
\fi
#2}}
\providecommand{\BIBdecl}{\relax}
\BIBdecl

\bibitem{lin2020shared}
T.-C. Lin, A.~U. Krishnan, and Z.~Li, ``Shared autonomous interface for reducing physical effort in robot teleoperation via human motion mapping,'' in \emph{2020 IEEE International Conference on Robotics and Automation (ICRA)}.\hskip 1em plus 0.5em minus 0.4em\relax IEEE, 2020, pp. 9157--9163.

\bibitem{losey2018review}
D.~P. Losey, C.~G. McDonald, E.~Battaglia, and M.~K. O'Malley, ``A review of intent detection, arbitration, and communication aspects of shared control for physical human--robot interaction,'' \emph{Applied Mechanics Reviews}, vol.~70, no.~1, p. 010804, 2018.

\bibitem{janner2022planning}
M.~Janner, Y.~Du, J.~B. Tenenbaum, and S.~Levine, ``Planning with diffusion for flexible behavior synthesis,'' \emph{arXiv preprint arXiv:2205.09991}, 2022.

\bibitem{yoneda2023noise}
T.~Yoneda, L.~Sun, G.~Yang, B.~Stadie, and M.~Walter, ``To the noise and back: Diffusion for shared autonomy,'' \emph{arXiv preprint arXiv:2302.12244}, 2023.

\bibitem{wang2025inference}
Y.~Wang, L.~Wang, Y.~Du, B.~Sundaralingam, X.~Yang, Y.-W. Chao, C.~P{\'e}rez-D’Arpino, D.~Fox, and J.~Shah, ``Inference-time policy steering through human interactions,'' in \emph{2025 IEEE International Conference on Robotics and Automation (ICRA)}.\hskip 1em plus 0.5em minus 0.4em\relax IEEE, 2025, pp. 15\,626--15\,633.

\bibitem{chi2025diffusion}
C.~Chi, Z.~Xu, S.~Feng, E.~Cousineau, Y.~Du, B.~Burchfiel, R.~Tedrake, and S.~Song, ``Diffusion policy: Visuomotor policy learning via action diffusion,'' \emph{The International Journal of Robotics Research}, vol.~44, no. 10-11, pp. 1684--1704, 2025.

\bibitem{ross2011reduction}
S.~Ross, G.~Gordon, and D.~Bagnell, ``A reduction of imitation learning and structured prediction to no-regret online learning,'' in \emph{Proceedings of the fourteenth international conference on artificial intelligence and statistics}.\hskip 1em plus 0.5em minus 0.4em\relax JMLR Workshop and Conference Proceedings, 2011, pp. 627--635.

\bibitem{shafiullah2022behavior}
N.~M. Shafiullah, Z.~Cui, A.~A. Altanzaya, and L.~Pinto, ``Behavior transformers: Cloning $ k $ modes with one stone,'' \emph{Advances in neural information processing systems}, vol.~35, pp. 22\,955--22\,968, 2022.

\bibitem{norman2013design}
D.~A. Norman, \emph{The Design of Everyday Things}.\hskip 1em plus 0.5em minus 0.4em\relax New York: Basic Books, 2013.

\bibitem{vermeulen2013crossing}
J.~Vermeulen, K.~Luyten, E.~Van Den~Hoven, and K.~Coninx, ``Crossing the bridge over norman's gulf of execution: revealing feedforward's true identity,'' in \emph{Proceedings of the SIGCHI Conference on Human Factors in Computing Systems}, 2013, pp. 1931--1940.

\bibitem{corso2024particle}
G.~Corso, Y.~Xu, V.~De~Bortoli, R.~Barzilay, and T.~Jaakkola, ``Particle guidance: Non-{I.I.D.} diverse sampling with diffusion models,'' in \emph{International Conference on Learning Representations ({ICLR})}, 2024.

\bibitem{yu2026guided}
D.~Yu, S.~Sanokowski, and M.~Khadiv, ``Guided discovery of new behaviors using diffusion policies,'' \emph{arXiv preprint arXiv:2606.08743}, 2026.

\bibitem{reddy2018shared}
S.~Reddy, A.~D. Dragan, and S.~Levine, ``Shared autonomy via deep reinforcement learning,'' \emph{arXiv preprint arXiv:1802.01744}, 2018.

\bibitem{schaff2020residual}
C.~Schaff and M.~R. Walter, ``Residual policy learning for shared autonomy,'' \emph{arXiv preprint arXiv:2004.05097}, 2020.

\bibitem{mcmahan2024shared}
B.~J. McMahan, Z.~Peng, B.~Zhou, and J.~C. Kao, ``Shared autonomy with ida: interventional diffusion assistance,'' \emph{Advances in Neural Information Processing Systems}, vol.~37, pp. 128\,330--128\,354, 2024.

\bibitem{yin2025dexteritygen}
Z.-H. Yin, C.~Wang, L.~Pineda, F.~Hogan, K.~Bodduluri, A.~Sharma, P.~Lancaster, I.~Prasad, M.~Kalakrishnan, J.~Malik \emph{et~al.}, ``Dexteritygen: Foundation controller for unprecedented dexterity,'' \emph{arXiv preprint arXiv:2502.04307}, 2025.

\bibitem{dragan2013policy}
A.~D. Dragan and S.~S. Srinivasa, ``A policy-blending formalism for shared control,'' \emph{The International Journal of Robotics Research}, vol.~32, no.~7, pp. 790--805, 2013.

\bibitem{javdani2015shared}
S.~Javdani, S.~S. Srinivasa, and J.~A. Bagnell, ``Shared autonomy via hindsight optimization,'' in \emph{Robotics: Science and Systems ({RSS})}, Rome, Italy, July 2015.

\bibitem{hauser2013recognition}
K.~Hauser, ``Recognition, prediction, and planning for assisted teleoperation of freeform tasks,'' \emph{Autonomous Robots}, vol.~35, no.~4, pp. 241--254, 2013.

\bibitem{losey2020controlling}
D.~P. Losey, K.~Srinivasan, A.~Mandlekar, A.~Garg, and D.~Sadigh, ``Controlling assistive robots with learned latent actions,'' in \emph{2020 IEEE International Conference on Robotics and Automation (ICRA)}.\hskip 1em plus 0.5em minus 0.4em\relax IEEE, 2020, pp. 378--384.

\bibitem{karamcheti2021learning}
S.~Karamcheti, A.~J. Zhai, D.~P. Losey, and D.~Sadigh, ``Learning visually guided latent actions for assistive teleoperation,'' in \emph{Learning for dynamics and control}.\hskip 1em plus 0.5em minus 0.4em\relax PMLR, 2021, pp. 1230--1241.

\bibitem{karamcheti2022lila}
S.~Karamcheti, M.~Srivastava, P.~Liang, and D.~Sadigh, ``Lila: Language-informed latent actions,'' in \emph{Conference on robot learning}.\hskip 1em plus 0.5em minus 0.4em\relax PMLR, 2022, pp. 1379--1390.

\bibitem{jeon2020shared}
H.~J. Jeon, D.~P. Losey, and D.~Sadigh, ``Shared autonomy with learned latent actions,'' \emph{arXiv preprint arXiv:2005.03210}, 2020.

\bibitem{clever2021assistive}
H.~M. Clever, A.~Handa, H.~Mazhar, K.~Parker, O.~Shapira, Q.~Wan, Y.~Narang, I.~Akinola, M.~Cakmak, and D.~Fox, ``Assistive tele-op: Leveraging transformers to collect robotic task demonstrations,'' \emph{arXiv preprint arXiv:2112.05129}, 2021.

\bibitem{song2024robot}
P.~Song, P.~Li, E.~Aertbeli{\"e}n, and R.~Detry, ``Robot trajectron: Trajectory prediction-based shared control for robot manipulation,'' in \emph{2024 IEEE International Conference on Robotics and Automation (ICRA)}.\hskip 1em plus 0.5em minus 0.4em\relax IEEE, 2024, pp. 5585--5591.

\bibitem{hao2025disco}
C.~Hao, K.~Lin, Z.~Xue, S.~Luo, and H.~Soh, ``{DisCo}: Language-guided manipulation with diffusion policies and constrained inpainting,'' \emph{IEEE Robotics and Automation Letters}, vol.~10, no.~10, pp. 9726--9733, 2025.

\bibitem{du2026dynaguide}
M.~Du and S.~Song, ``{DynaGuide}: Steering diffusion polices with active dynamic guidance,'' in \emph{Advances in Neural Information Processing Systems ({NeurIPS})}, vol.~38, 2025.

\bibitem{morshed2025diverseflow}
M.~M. Morshed and V.~Boddeti, ``Diverseflow: Sample-efficient diverse mode coverage in flows,'' in \emph{2025 IEEE/CVF Conference on Computer Vision and Pattern Recognition (CVPR)}.\hskip 1em plus 0.5em minus 0.4em\relax IEEE, 2025, pp. 23\,303--23\,312.

\bibitem{jalali2026sparke}
M.~Jalali, H.~Lei, A.~Gohari, and F.~Farnia, ``{SPARKE}: Scalable prompt-aware diversity and novelty guidance in diffusion models via {RKE} score,'' in \emph{Advances in Neural Information Processing Systems ({NeurIPS})}, vol.~38, 2025.

\bibitem{longhini2026behavioral}
A.~Longhini, D.~Emukpere, J.-M. Renders, and S.~Kim, ``Behavioral mode discovery for fine-tuning multimodal generative policies,'' in \emph{International Conference on Machine Learning ({ICML})}, 2026.

\bibitem{wagenmaker2025steering}
A.~Wagenmaker, M.~Nakamoto, Y.~Zhang, S.~Park, W.~Yagoub, A.~Nagabandi, A.~Gupta, and S.~Levine, ``Steering your diffusion policy with latent space reinforcement learning,'' in \emph{Conference on Robot Learning ({CoRL})}, 2025.

\bibitem{gregor2016variational}
K.~Gregor, D.~J. Rezende, and D.~Wierstra, ``Variational intrinsic control,'' \emph{arXiv preprint arXiv:1611.07507}, 2016.

\bibitem{eysenbach2018diversity}
B.~Eysenbach, A.~Gupta, J.~Ibarz, and S.~Levine, ``Diversity is all you need: Learning skills without a reward function,'' \emph{arXiv preprint arXiv:1802.06070}, 2018.

\bibitem{sharma2019dynamics}
A.~Sharma, S.~Gu, S.~Levine, V.~Kumar, and K.~Hausman, ``Dynamics-aware unsupervised discovery of skills,'' \emph{arXiv preprint arXiv:1907.01657}, 2019.

\bibitem{niekum2015learning}
S.~Niekum, S.~Osentoski, G.~Konidaris, S.~Chitta, B.~Marthi, and A.~G. Barto, ``Learning grounded finite-state representations from unstructured demonstrations,'' \emph{The International Journal of Robotics Research}, vol.~34, no.~2, pp. 131--157, 2015.

\bibitem{krebs2022bimanual}
F.~Krebs and T.~Asfour, ``A bimanual manipulation taxonomy,'' \emph{IEEE Robotics and Automation Letters}, vol.~7, no.~4, pp. 11\,031--11\,038, 2022.

\bibitem{grannen2023stabilize}
J.~Grannen, Y.~Wu, B.~Vu, and D.~Sadigh, ``Stabilize to act: Learning to coordinate for bimanual manipulation,'' in \emph{Conference on robot learning}.\hskip 1em plus 0.5em minus 0.4em\relax PMLR, 2023, pp. 563--576.

\bibitem{chiacchio1996direct}
P.~Chiacchio, S.~Chiaverini, and B.~Siciliano, ``Direct and inverse kinematics for coordinated motion tasks of a two-manipulator system,'' \emph{Journal of Dynamic Systems, Measurement, and Control}, vol. 118, no.~4, pp. 691--697, 1996.

\bibitem{park2015extended}
H.~A. Park and C.~G. Lee, ``Extended cooperative task space for manipulation tasks of humanoid robots,'' in \emph{2015 IEEE International Conference on Robotics and Automation (ICRA)}.\hskip 1em plus 0.5em minus 0.4em\relax IEEE, 2015, pp. 6088--6093.

\bibitem{ho2020denoising}
J.~Ho, A.~Jain, and P.~Abbeel, ``Denoising diffusion probabilistic models,'' in \emph{Advances in Neural Information Processing Systems}, vol.~33, 2020, pp. 6840--6851.

\bibitem{dhariwal2021diffusion}
P.~Dhariwal and A.~Nichol, ``Diffusion models beat {GANs} on image synthesis,'' in \emph{Advances in Neural Information Processing Systems ({NeurIPS})}, vol.~34, 2021, pp. 8780--8794.

\bibitem{peebles2023scalable}
W.~Peebles and S.~Xie, ``Scalable diffusion models with transformers,'' in \emph{2023 IEEE/CVF International Conference on Computer Vision (ICCV)}.\hskip 1em plus 0.5em minus 0.4em\relax IEEE, 2023, pp. 4172--4182.

\bibitem{seitzer2022pitfalls}
M.~Seitzer, A.~Tavakoli, D.~Antic, and G.~Martius, ``On the pitfalls of heteroscedastic uncertainty estimation with probabilistic neural networks,'' \emph{arXiv preprint arXiv:2203.09168}, 2022.

\bibitem{mcinnes2017hdbscan}
L.~McInnes, J.~Healy, and S.~Astels, ``hdbscan: Hierarchical density based clustering,'' \emph{Journal of Open Source Software}, vol.~2, no.~11, p. 205, 2017.

\bibitem{efron2011tweedie}
B.~Efron, ``Tweedie's formula and selection bias,'' \emph{Journal of the American Statistical Association}, vol. 106, no. 496, pp. 1602--1614, 2011.

\bibitem{radford2021clip}
A.~Radford, J.~W. Kim, C.~Hallacy, A.~Ramesh, G.~Goh, S.~Agarwal, G.~Sastry, A.~Askell, P.~Mishkin, J.~Clark, G.~Krueger, and I.~Sutskever, ``Learning transferable visual models from natural language supervision,'' in \emph{International Conference on Machine Learning ({ICML})}, 2021, pp. 8748--8763.

\bibitem{song2021ddim}
J.~Song, C.~Meng, and S.~Ermon, ``Denoising diffusion implicit models,'' in \emph{International Conference on Learning Representations ({ICLR})}, 2021.

\bibitem{barreiros2026careful}
J.~Barreiros, A.~Beaulieu, A.~Bhat, R.~Cory, E.~Cousineau, H.~Dai, C.-H. Fang, K.~Hashimoto, M.~Z. Irshad, M.~Itkina \emph{et~al.}, ``A careful examination of large behavior models for multitask dexterous manipulation,'' \emph{Science Robotics}, vol.~11, no. 113, p. eaea6201, 2026.

\bibitem{chi2024universal}
C.~Chi, Z.~Xu, C.~Pan, E.~Cousineau, B.~Burchfiel, S.~Feng, R.~Tedrake, and S.~Song, ``Universal manipulation interface: In-the-wild robot teaching without in-the-wild robots,'' \emph{arXiv preprint arXiv:2402.10329}, 2024.

\end{thebibliography}

\clearpage
\twocolumn[]
\appendices

\begin{figure*}[t]
    \centering
    \includegraphics[width=0.85\textwidth]{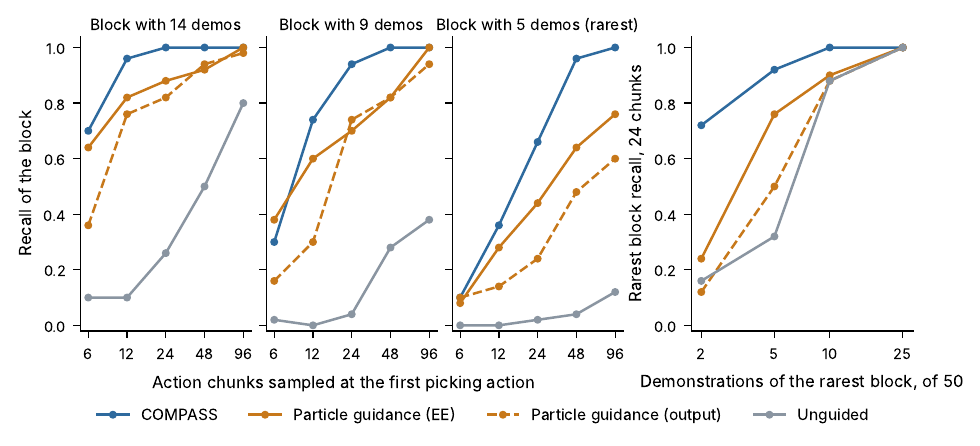}
    \caption{Recall on \texttt{BlockStack}, at the first picking action of 50 held-out scenes, one trial each. Left: for each of the three less demonstrated blocks, ordered from most to least demonstrated, the fraction of scenes in which the discovered set contains that block, against the number of action chunks sampled, for the policy of Section~\ref{sec:experiments}. COMPASS samples up to 48 action chunks in two passes and 96 in four. Right: recall of the rarest block as its number of demonstrations grows, with the policy and predictor retrained for each count, with 24 action chunks per trial.}
    \label{fig:bs-coverage}
\end{figure*}

\begin{figure*}[ht]
    \centering
    \includegraphics[width=0.8\textwidth]{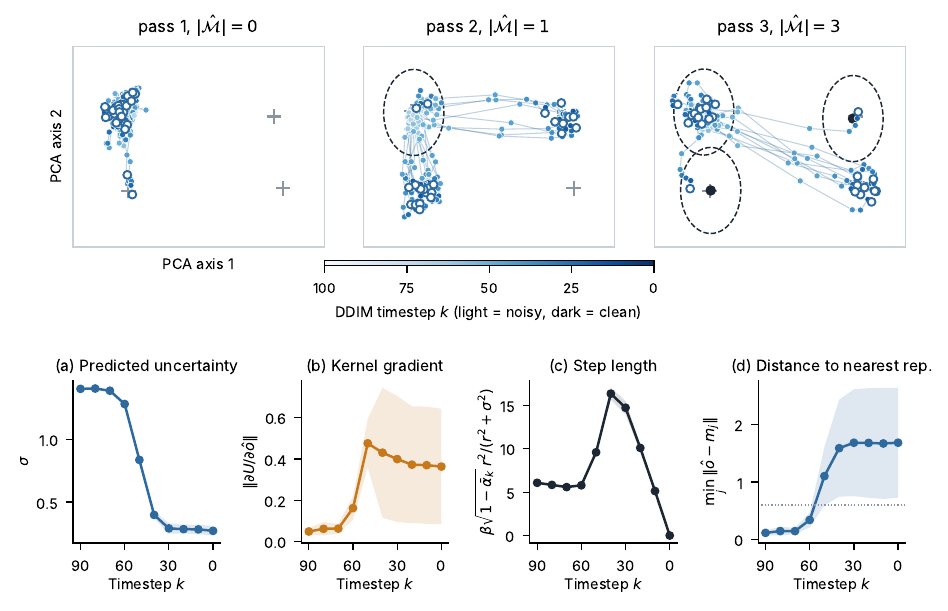}
    \caption{Guidance on \texttt{BlockStack} at one scene. Top: predicted outcomes of 24 particles at each of the 10 DDIM steps of three passes, projected onto the first two principal axes of the pooled outcomes and colored by step. Crosses mark the four blocks. Filled dots are the representatives at the start of the pass with their radius $r$ neighborhoods, hollow dark markers their positions in the previous pass, and hollow blue markers the final predictions. Bottom: per step quantities in the second pass, means over particles and over 50 scenes with one standard deviation. (a) Predicted uncertainty $\sigma$. (b) Kernel gradient at the predicted outcome, which sets the direction of the update. (c) Step length in action chunk space, the scalar of Eq.~\eqref{eq:repulsion-update}. (d) Distance from the prediction to the nearest representative, with $r$ dotted.}
    \label{fig:bs-guidance}
\end{figure*}

\section{Additional Experiments and Analyses}
\label{app:experiments}

Table~\ref{tab:modes} scores each method's offered modes against human labels at 187 \texttt{MealAssist} decision points. This appendix adds three analyses that do not need an annotator. Appendix~\ref{app:coverage} scores mode recall against ground truth on \texttt{BlockStack}, both for the policy of Section~\ref{sec:experiments} and for policies retrained with one block made progressively rarer in the demonstrations. Appendix~\ref{app:window} identifies the denoising steps at which the outcome predictor is already accurate but the policy has not yet committed to a mode. Outcome guidance can act only at these steps. Appendix~\ref{app:ablations} reports further ablations and hyperparameter sweeps.

\subsection{Mode Recall Against Ground Truth}
\label{app:coverage}

\paragraph{Ground truth modes on \texttt{BlockStack}}
\texttt{BlockStack} has four blocks in a row. By task design, the left hand picks the two blocks on the left and the right hand picks the two on the right. The hand therefore follows from the block, and the only choice at each picking action is which block to pick. The operator's intent $g$ specifies the order in which the four blocks are stacked. We evaluate at the first picking action of each episode, where all four blocks remain. We run the detector of Section~\ref{sec:approach-decisions} on each sampled action chunk and read the gripper position at the chunk's first decision point. We label the chunk with the block that lies within 40 mm of that position, and this label is the action chunk's ground truth mode. Otherwise the chunk picks nothing, and we count it as spurious. We also count a chunk as spurious if its first decision point is not a gripper closing. This labeling yields four ground truth modes, one per block. The 50 demonstrations contain 22, 14, 9, and 5 of them.

\paragraph{Recall against the number of samples}
We score a discovered mode set by \emph{block recall}, whether a block has at least one representative in the set. Figure~\ref{fig:bs-coverage} (left) plots the recall of each block against the number of action chunks each method samples. Each point is the fraction of 50 held-out scenes, with one trial per scene, in which the block was found. The most demonstrated block is found by every method at every budget and is omitted. The policy is far more collapsed than its demonstrations. Among unguided samples, 90\% pick the dominant block and 7\% pick the second. Under 3\% pick either of the remaining two, although those two account for 14 of the 50 demonstrations. Unguided sampling therefore rarely recovers more than one block, even with 96 action chunks. Particle guidance recovers about three blocks with 24 action chunks, with a wide spread across trials. Repulsion in end-effector space works better than in output space, consistent with Table~\ref{tab:modes}. COMPASS recovers all four blocks in nearly every trial with 48 action chunks.

\paragraph{Rarest block recall against its demonstration count}
The right panel of Figure~\ref{fig:bs-coverage} isolates the effect of demonstration frequency. We take the block with the fewest demonstrations and build four training sets of 50 demonstrations each. In these sets, that block is picked first in 25, 10, 5, or 2 episodes, and the remaining episodes are split evenly across the other three blocks. We retrain the policy and the predictor on each set. We then score \emph{rarest block recall}, the fraction of trials whose discovered set contains that block, with 24 action chunks per trial. The policy amplifies the imbalance. A block picked first in 2 of the 50 demonstrations appears in 0.4\% of unguided samples, about one sample in 250. Unguided recall tracks that frequency. Particle guidance falls to 0.32 in end-effector space and 0.16 in output space. COMPASS still offers the block in three trials out of four. Policies trained on uncurated data contain behaviors with similarly few supporting demonstrations. These are the behaviors an operator is most likely to ask for, since an operator intervenes when the default behavior is not the intended one.

\paragraph{Guidance through the denoising process}
Figure~\ref{fig:bs-guidance} follows the predicted outcomes of 24 particles through three successive passes at one \texttt{BlockStack} scene. We record the predictions at each of the 10 DDIM steps where guidance acts and project them onto the first two principal axes of the pooled final outcomes. The crosses mark the four blocks' ground truth outcomes projected onto the same axes. On this scene they show that the first axis separates the left hand blocks from the right hand blocks and the second separates the two blocks within each hand. This follows from $f$, since changing hands moves a different gripper's keypoints by far more than changing blocks within a hand does. The projection is illustrative. A prediction taken before denoising is complete may have a component outside this plane.

The top row shows where the predictions start, how many blocks an unguided pass finds, and how a representative redirects the next pass. At high noise the predictions nearly coincide. The input carries little information, so the predictor returns close to the conditional mean, which for this policy lies on the dominant block. DDIM is deterministic, so each particle's predictions trace a path that separates from the others as denoising proceeds. The first pass is unguided and places every particle on the dominant block. The second pass pushes the particles onto the other three blocks. Two of those blocks collect enough pooled samples to become representatives, and the third pass fills the last one. In every pass, a few particles still end on a block that already has a representative.

The bottom row shows why the push lands in the right steps. The kernel gradient at the predicted outcome, $\|\partial U/\partial \hat{o}\|$, tells whether there is anything to push against. At high noise the predictions coincide near the conditional mean and $\sigma^2$ is large, so the kernel is flat and the gradient is near zero. It rises at $k = 60$, once the predictions separate and some sit near a representative. Eq.~\eqref{eq:repulsion-update} normalizes this gradient, so it fixes the direction of the update and the confidence factor $r^2/(r^2+\sigma^2)$ decides how far the sample moves. That step length peaks at $k = 30$, after the predictor has become reliable. The two gates overlap in the steps that Appendix~\ref{app:window} identifies, so the push acts where the prediction can be trusted and before the policy has committed.

\subsection{When Outcome Prediction Is Informative}
\label{app:window}

Guiding by outcome during denoising rests on a timing assumption. The predictor must know where an action chunk is headed before the policy commits to a mode. If the predictor became reliable only after commitment, a push could only distort a trajectory the policy had already chosen. It could not move the trajectory to another mode. We measure when each event happens.

\paragraph{Predictor accuracy and policy commitment}
We measure both as functions of the timestep $k$ of the policy's training schedule, which runs from $K = 100$ at pure noise to $0$ at the clean action chunk. At inference the policy visits 10 of these timesteps, $k = 90, 80, \ldots, 0$. \emph{Predictor accuracy} $u(k)$ is the fraction of held-out demonstration segments on which $\varphi_\phi$ predicts the outcome within $r$. We noise each segment's action chunk to timestep $k$ and compare the prediction to the outcome the segment reached. Noising a clean chunk to any $k$ is a single closed-form step, so we measure $u(k)$ at every $k$ and not only at the 10 timesteps the sampler visits.
\emph{Policy commitment} $c(k)$ is the fraction of unguided samples whose clean estimate at timestep $k$ already agrees with their final outcome. We read commitment from the sampler's clean estimate, the Tweedie estimate~\cite{efron2011tweedie} of the final chunk given $\zeta_k$,
\begin{equation}
\hat{\zeta}_0 = \big(\zeta_k - \sqrt{1-\bar{\alpha}_k}\,\epsilon_\theta(\zeta_k, k, c)\big)\big/\sqrt{\bar{\alpha}_k},
\label{eq:tweedie}
\end{equation}
and count a particle as committed once $f(\hat{\zeta}_0)$ lies within $r$ of its final outcome. This is a proxy. Agreement with the final outcome shows that unguided denoising no longer changes the mode, not that a guided push could not. We read $c(k)$ as the point past which the sampler is settling, and the sweep of $\beta$ in Appendix~\ref{app:ablations} as the direct test of how much push late steps tolerate.

\begin{figure*}[t]
    \centering
    \includegraphics[width=0.85\textwidth]{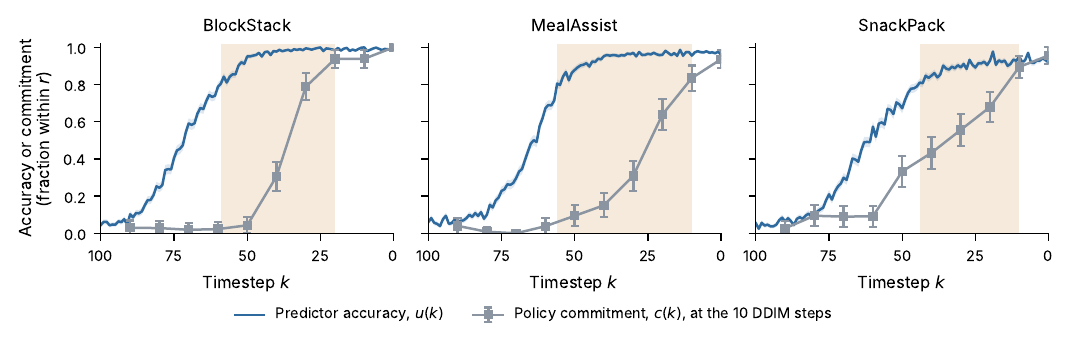}
    \caption{Predictor accuracy and policy commitment against the denoising timestep. Blue is the fraction of held out segments on which $\varphi_\phi$ predicts the outcome within $r$ at timestep $k$, measured at every $k$. Grey is the fraction of unguided particles whose clean estimate has settled within $r$ of its own final outcome, measured at the 10 DDIM steps the sampler visits. The shaded band marks the steps at which the predictor is informative and the policy is still uncommitted, which are 3, 4, and 3 of the 10 DDIM steps on the three tasks.}
    \label{fig:window}
\end{figure*}

\begin{table}[t]
\centering
\footnotesize
\setlength{\tabcolsep}{3.5pt}
\begin{tabular}{@{}lcccc@{}}
\toprule
Variant & Valid$\uparrow$ & Rare$\uparrow$ & Spurious$\downarrow$ & Error (mm)$\downarrow$ \\
\midrule
COMPASS (full) & \textbf{4.6}\,{\tiny$\pm$.07} & \textbf{0.72}\,{\tiny$\pm$.03} & \textbf{0.4}\,{\tiny$\pm$.04} & \textbf{38} \\
no $\sigma^2$ in kernel or step & 4.4\,{\tiny$\pm$.08} & 0.67\,{\tiny$\pm$.03} & 1.1\,{\tiny$\pm$.07} & 40 \\
$\sigma^2$ in kernel only & 4.5\,{\tiny$\pm$.07} & 0.70\,{\tiny$\pm$.03} & 0.7\,{\tiny$\pm$.06} & 38 \\
point head, $\ell_2$ loss & 4.2\,{\tiny$\pm$.08} & 0.61\,{\tiny$\pm$.03} & 1.3\,{\tiny$\pm$.08} & 41 \\
\bottomrule
\end{tabular}
\caption{Design ablations on the \texttt{MealAssist} decision points of Section~\ref{sec:exp-q2}, means $\pm$ standard errors over those states. Error is the predictor's mean outcome error on held-out segments at DDIM step $k = 50$. The first three rows share one predictor.}
\label{tab:ablations}
\end{table}

\begin{figure*}[t]
    \centering
    \includegraphics[width=0.75\textwidth]{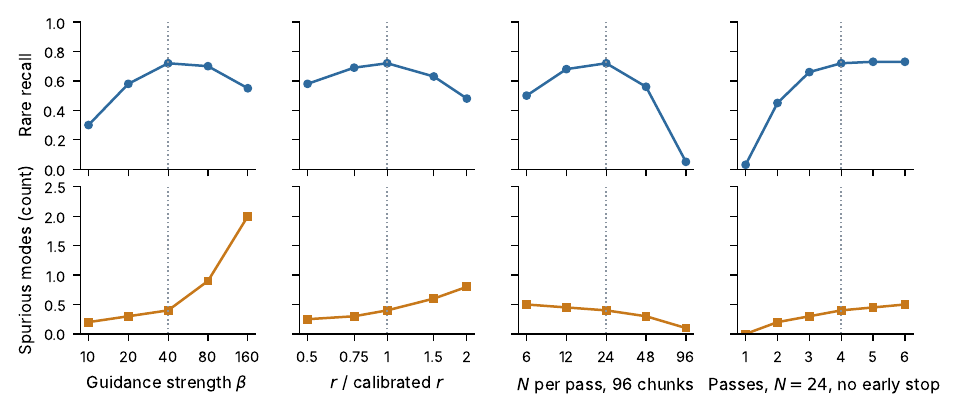}
    \caption{Hyperparameter sweeps on the \texttt{MealAssist} states of Table~\ref{tab:modes}, one quantity at a time with the rest at the values in Table~\ref{tab:hparams}. Points are means over the 187 states; standard errors are at the scale of Table~\ref{tab:modes}. From left: guidance strength $\beta$, mode radius $r$ relative to its calibrated value, particles per pass $N$ at a fixed budget of 96 action chunks ($96/N$ passes, no early stopping), and number of passes at $N = 24$ with no early stopping. COMPASS is robust near the values it uses and degrades at the extremes.}
    \label{fig:sweeps}
\end{figure*}

\paragraph{Result}
On every task, $u(k)$ rises before $c(k)$ does (Figure~\ref{fig:window}). Between the two curves, where $u(k) > 0.8$ and $c(k) < 0.8$, the predictor is informative and the unguided sampler has not yet settled. This range contains 3, 4, and 3 of the 10 DDIM steps on \texttt{BlockStack}, \texttt{MealAssist}, and \texttt{SnackPack}. It persists even on \texttt{SnackPack}, whose grasp point modes are the finest of the three tasks. The guidance rule of Eq.~\eqref{eq:repulsion-update} concentrates its push on these steps. Before them, $\sigma^2$ is large and the factor $r^2/(r^2+\sigma^2)$ suppresses pushes on unreliable predictions. After them, $\sqrt{1-\bar{\alpha}_k}$ is small and a committed sample is barely perturbed. Because only 3 or 4 steps are informative, $\beta$ must be large enough to move a particle between modes within them. This requirement sets the lower end of the usable range in Figure~\ref{fig:sweeps}.

\subsection{Ablations and Sensitivity}
\label{app:ablations}

Every ablation follows the protocol of Section~\ref{sec:exp-q2} and the offline configuration of Table~\ref{tab:hparams}, with 24 particles per denoising pass and 6 passes maximum in total.

\paragraph{Predicted variance in the kernel and in the step}
The predicted variance $\sigma^2$ enters Eqs.~\eqref{eq:repulsion-energy} and~\eqref{eq:repulsion-update} twice. It widens the kernel and it shrinks the step. Removing both leaves rare recall nearly unchanged and raises the spurious count from 0.4 to 1.1 (Table~\ref{tab:ablations}). Without them, an uncertain prediction pushes as hard as a confident one. Removing only the step attenuation accounts for about half of that increase. The kernel width sets how far a push reaches. The attenuation decides whether the push happens at all.

\paragraph{Point head against Gaussian head}
A predictor with a point head and an $\ell_2$ loss has no $\sigma^2$, so at inference it behaves like the previous ablation. It also predicts less accurately, with 8\% higher outcome error at $k = 50$. The variance weighted loss lets the Gaussian head discount segments whose outcome is genuinely ambiguous at a given noise level. The point head has to fit them.

\paragraph{Hyperparameter sweeps}
Figure~\ref{fig:sweeps} varies the four COMPASS hyperparameters one at a time. (1) Rare recall is flat for $\beta$ from 40 to 80. At $\beta = 160$ the push carries samples into regions of $\mathcal{O}$ that no mode of the policy occupies, and the spurious count rises. (2) Rare recall is flat for $r$ from 0.75 to 1 times its calibrated value. (3) At a fixed budget, a larger $N$ means fewer passes, so more of the budget goes to the unguided first pass. A smaller $N$ slows the growth of $\hat{\mathcal{M}}(s)$, since a mode becomes a representative only once three pooled samples land in it. (4) Rare recall saturates after four passes.

\section{Implementation and Experimental Details}
\label{app:details}

\subsection{Diffusion policies}
\label{app:policy-details}

COMPASS takes the policy as given. It only needs what Section~\ref{sec:problem-formulation} assumes: a frozen diffusion policy and a small subset of the demonstrations it was trained on. It does not change the policy's weights. The details below describe the policies we trained for our experiments, not requirements of the method.

\paragraph{Architecture}
Each task has its own policy. The denoiser is a diffusion transformer with width 768, 8 blocks, and 12 heads, conditioned on the diffusion step through adaptive layer normalization. The policy observes three egocentric RGB images, one from the head camera and one from each wrist camera. A CLIP~\cite{radford2021clip} ViT-B/16 encoder encodes each image. The three embeddings are concatenated with the proprioceptive state and projected to the conditioning vector $c$. The policy conditions on $n_{\mathrm{obs}} = 2$ observation steps. We train the policy as a 100-step DDPM with the squared cosine schedule, $\epsilon$ prediction, and clipped samples. At inference, it samples with DDIM~\cite{song2021ddim} in 10 steps, at training timesteps $k = 90, 80, \ldots, 0$. DDIM reuses the trained network as is, since both samplers share the same noise schedule. Every method in Section~\ref{sec:experiments} uses this sampler, and the predictor reads the timestep $k$ of the current DDIM step.

\paragraph{Action representation}
We follow the action representation of Large Behavior Models (LBM)~\cite{barreiros2026careful}, which uses the relative trajectory representation of UMI~\cite{chi2024universal}. The proprioceptive state is the pose of each end effector and the width of each gripper in the pelvis frame, 20 numbers with each rotation given by two columns of its rotation matrix. Each action in a chunk is a rigid transform relative to the pose the robot observed when the chunk was requested, together with a gripper width. Observations are relative in the same way and also include the pose of one hand in the frame of the other. Decoding a chunk to absolute poses is therefore a composition of known transforms, which is why $f$ can read the configuration at $\tau$ from a sampled chunk with no dynamics model.

\paragraph{Long-horizon chunks}
A longer prediction horizon improves how well COMPASS separates modes. COMPASS reads a sample's outcome at its next decision point, or at the end of the chunk if no decision point falls inside it. In our long-horizon tasks the branching behaviors may separate seconds after a decision, while 16 actions at 10 fps only cover 1.6 s~\cite{chi2025diffusion}, so with a standard horizon many samples would end before their behaviors diverge and would look alike in $\mathcal{O}$. Adding many more more actions at the same spacing is a poor fix, since fine motion seconds ahead varies across demonstrations and averages out in training, while every extra action raises the cost of each denoising step. We instead use $H = 32$ actions, dense near the present and spaced at a growing stride further out, so the policy predicts fine motion where the robot executes it. The stride grows exponentially at a rate $\gamma = 1.5$, which is mild, and $\gamma \to 0$ recovers uniform spacing. With $n_a = 8$ executed steps, a reach of 5 s, and 10 fps, the offsets are dense from $-1$ to 15 and then
\[
17, 18, 20, 22, 23, 25, 27, 30, 32, 35, 37, 40, 43, 47, 50.
\] The robot executes the first 8 steps and replans, so the policy stays as reactive as one with a short horizon. The tail is never executed directly, but segmentation, outcome reading, and preview use it. It also lets the selected mode persist past the executed steps, since the follow guide of Section~\ref{sec:approach-execution} holds later replans to the selected chunk's tail, which reaches the next decision point.

\paragraph{Training}
For training, we use 300k steps of AdamW at learning rate $10^{-4}$, batch 64, cosine decay with 500 warm-up steps, an exponential moving average of the weights, and random crop augmentation. One policy takes 9 hours to train on one A100.

\subsection{Outcome predictor}
\label{app:predictor-details}

\paragraph{Architecture}
$\varphi_\phi$ is a six-layer transformer of width 384 with 8 heads, about 17.5M parameters. For comparison, the policy's denoiser has about 177M and its frozen CLIP encoder about 86M. The predictor takes the same three inputs as the denoiser in Figure~\ref{fig:method}: the noised action chunk $\zeta_k$, the diffusion step $k$, and the fused observation conditioning $c$. Two 1D convolutions along the horizon and a linear projection encode the chunk into one token, and a linear projection brings $c$ to the model width as a second token, so the predictor sees the observation the policy sees. A third, learned readout token completes the sequence. It carries no input and serves only to collect the prediction at its output position, like the class token of a vision transformer, which is why it does not appear in Figure~\ref{fig:method}. The step $k$ enters through a sinusoidal embedding and conditions every block by AdaLN-Zero~\cite{peebles2023scalable}. The readout token's output feeds two heads. A configuration head produces the 20-dimensional configuration $\hat{s}$, with a sigmoid on the gripper channels, and a scalar head produces the log variance. The predicted outcome is $\hat{o} = f(\hat{s})$.

\paragraph{Training data}
We segment every demonstration with the detector of Appendix~\ref{app:decision-details} and place one example at each decision point. The input is the demonstration's chunk at that point, forward noised to a step $k$ drawn uniformly from the policy's schedule. The target is the configuration at the next decision point. The observation is provided as $c$ and dropped with probability 0.5.

\paragraph{Loss and training}
With $\hat{o} = f(\hat{s})$ and $o^\star = f(s^\star)$ in the 26-dimensional outcome space, the loss is the variance-weighted negative log-likelihood by Seitzer et al.~\cite{seitzer2022pitfalls},
\begin{equation}
\mathcal{L} = \lfloor\sigma^2\rfloor^{\beta_{\mathrm{nll}}}\cdot\tfrac{1}{2}\Big(\frac{\lVert \hat{o} - o^\star\rVert^2}{\sigma^2} + D\log\sigma^2\Big), \quad D = 26,
\end{equation}
with $\lfloor\cdot\rfloor$ a stop gradient and $\beta_{\mathrm{nll}} = 0.5$. The variance is one scalar shared across the 26 dimensions. The loss is in outcome units, so $\sigma^2$ is directly comparable to $r^2$ in Eq.~\eqref{eq:repulsion-energy}. Training runs for 40k steps of AdamW at learning rate $10^{-4}$, batch 32, 500 warm up steps, and gradient clipping at 10, under 1 hour on one A100. Like the policy, one predictor is trained per task.

\subsection{Decision point detection}
\label{app:decision-details}

\begin{table}[t]
\centering
\footnotesize
\setlength{\tabcolsep}{5pt}
\begin{tabular}{@{}llr@{}}
\toprule
Symbol & Meaning & Value \\
\midrule
$\epsilon_v$ & coupled if relative translation rate below & 0.02 m/s \\
$\epsilon_\omega$ & coupled if relative rotation rate below & 0.15 rad/s \\
$\epsilon_{\mathrm{arm}}$ & arm counts as still if speed below & 0.02 m/s \\
$\gamma$ & gripper open above, closed below & 0.75 \\
$t_{\min}$ & shortest regime phase kept & 1.5 s \\
\bottomrule
\end{tabular}
\caption{Decision point detector parameters shared across all three tasks.}
\label{tab:thresholds}
\end{table}

Section~\ref{sec:approach-decisions} names two proprioceptive signals and states that one set of thresholds serves all three tasks. This section gives the thresholds and shows the segmentation.

\paragraph{Signals}
Let $T_L(t), T_R(t) \in SE(3)$ be the end-effector poses and $q_L(t), q_R(t) \in [0,1]$ the normalized gripper widths along a chunk. The inter-hand transform $T_{LR}(t) = T_L(t)^{-1}T_R(t)$ has translation $p_{LR}$ and rotation $R_{LR}$. Its rates are
\begin{align}
v_{\mathrm{rel}}(t) &= \tfrac{1}{\Delta t}\,\lVert p_{LR}(t{+}1) - p_{LR}(t)\rVert, \\
\omega_{\mathrm{rel}}(t) &= \tfrac{1}{\Delta t}\,\angle\!\big(R_{LR}(t)^{\!\top}R_{LR}(t{+}1)\big),
\end{align}
with $\angle(R) = \arccos\big(\tfrac{\operatorname{tr}R - 1}{2}\big)$. Note that a sampled action chunk sits on the nonuniform offsets of Appendix~\ref{app:policy-details}, so before computing these rates we resample it linearly onto the 10 fps frame grid. The thresholds, the smoothing window, and the minimum durations below all refer to that grid. The rates thus measure how fast the hands move relative to each other rather than relative to the world. E.g., two hands carrying a box have high world speed and near zero relative speed. Every series is smoothed by a centered moving average of five frames. With $v_L, v_R$ the arm speeds in the world frame, each frame receives a regime,
\begin{equation}
\rho(t) =
\begin{cases}
\textsc{coupled} & \text{if } v_{\mathrm{rel}} < \epsilon_v \ \text{and}\ \omega_{\mathrm{rel}} < \epsilon_\omega, \\
\textsc{leader--follower} & \text{else if } \min(v_L, v_R) < \epsilon_{\mathrm{arm}}, \\
\textsc{parallel} & \text{otherwise.}
\end{cases}
\end{equation}
Regime phases shorter than $t_{\min}$ are merged into their neighbors. A gripper transition is a frame at which $q_L$ or $q_R$ crosses $\gamma$. Decision points are the union of regime transitions and gripper transitions. Table~\ref{tab:thresholds} lists our hyperparameters. We calibrated them once on \texttt{BlockStack} demonstrations and shared across the other two tasks as well.

\begin{table}[t]
\centering
\footnotesize
\setlength{\tabcolsep}{5pt}
\begin{tabular}{@{}llr@{}}
\toprule
\multicolumn{3}{@{}l}{\emph{Sampling budget}} \\
\midrule
$N$ & particles per pass & 24 \\
$n_p$ & patience, stale passes before stopping & 1 \\
$P$ & maximum passes, deployment / offline study & 4 / 6 \\
& chunks per decision point, maximum & 96 / 144 \\
\midrule
\multicolumn{3}{@{}l}{\emph{Shared across tasks}} \\
\midrule
$\beta$ & guidance strength & 40 \\
$\rho$ & keypoint template radius & 50 mm \\
$w_q$ & gripper weight in $f$ & 300 mm \\
& HDBSCAN minimum cluster size & 3 \\
$K$ & training timesteps, DDPM & 100 \\
& inference steps, DDIM & 10 \\
$H$, $n_a$ & chunk actions, executed steps & 32, 8 \\
& predictor observation dropout & 0.5 \\
& follow guide weight, decay floor & 20, 0.1 \\
\midrule
\multicolumn{3}{@{}l}{\emph{Per task}} \\
\midrule
$r$ & \texttt{BlockStack} & 60 mm \\
$r$ & \texttt{MealAssist} & 60 mm \\
$r$ & \texttt{SnackPack} & 45 mm \\
\bottomrule
\end{tabular}
\caption{COMPASS hyperparameters.}
\label{tab:hparams}
\end{table}

\begin{figure*}[t]
    \centering
    \includegraphics[width=\textwidth]{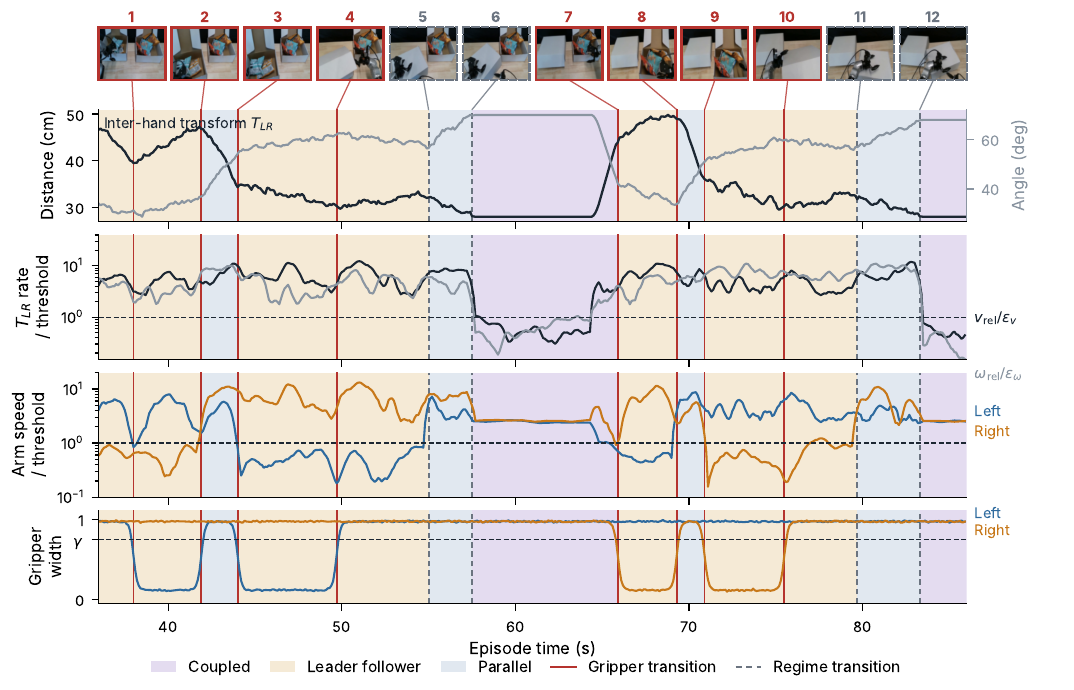}
    \caption{Decision points on one \texttt{SnackPack} episode. Top row shows the head camera frame at each decision point. Below, the inter-hand transform, its rates, each arm's speed, and the gripper widths, with rates and speeds divided by their thresholds so the dashed line marks each threshold. Bands indicate different regimes we identify through the detector.}
    \label{fig:segmentation}
\end{figure*}

\paragraph{Segmentation across tasks}
One set of thresholds is able to recover the structure of all three tasks. On \texttt{BlockStack} every placement ends at a gripper transition. On \texttt{MealAssist} the episode alternates between parallel reaching and leader-follower food serving, e.g., when one hand steadies the plate. \texttt{SnackPack} mixes all three regimes. Figure~\ref{fig:segmentation} shows 50 s of one episode, in which the robot closes both boxes. Two example moments help us understand what each signal contributes. While the left hand folds the flaps of the first box, every grasp and release crosses $\gamma$ and marks a decision point (frames 1 to 3). When both hands push the closed box back to its place, nothing changes at the grippers, but the inter-hand transform holds still and both rates fall below their thresholds, so the detector marks the start of that phase from the inter-hand transform alone (frames 6 and 12).

\subsection{Mode extraction and guidance}
\label{app:guidance-details}

\paragraph{Clustering}
We cluster the pool of outcomes at a decision point with HDBSCAN~\cite{mcinnes2017hdbscan}, with the cluster selection threshold set to $r$ and a minimum cluster size of 3. Points HDBSCAN marks as noise are assigned to their nearest cluster. We allow a single cluster, and if HDBSCAN marks every point as noise, the pool forms one cluster. Both cases arise in the unguided first pass when all samples land on the dominant mode. Each cluster is represented by its medoid, the pooled outcome nearest the cluster centroid, so every representative is a chunk the policy produced and can execute. The pool persists across passes and is clustered again in full after each, so a representative can move as evidence accumulates.

\paragraph{Calibrating $r$}
The radius sets the smallest difference at which two behaviors count as distinct. We collect the outcomes at every decision point of the held-out demonstrations, sweep a candidate radius from 10 mm to 600 mm, cluster at each, and record the number of clusters. At small radii the count is unstable, because the spread within one mode splits it into several clusters. Once the radius exceeds that spread, the count levels off and stays flat until the radius grows large enough to merge distinct modes. We take the midpoint of the flat range. The calibration takes seconds and uses no labels.

\paragraph{Hyperparameters}
Table~\ref{tab:hparams} lists every parameter of COMPASS. The two studies share every parameter but the pass cap, and only $r$ varies by task. At deployment, with $N = 24$ particles and at most 4 passes, a decision point costs at most 96 guided chunks. The follow guide of Section~\ref{sec:approach-execution} is the trajectory objective of Appendix~\ref{app:baseline-details} with the selected chunk as reference. The reference is interpolated at the new chunk's frame offsets, re-encoded against the current anchor, and weighted per step by $w_h = \lambda^{\,u_h}$, where $u_h \in [0,1]$ is the step's position along the reference and $\lambda$ is the decay floor. It uses the stochastic sampling update with 4 MCMC steps and the weight in Table~\ref{tab:hparams}. Each of the 10 DDIM steps of a guided chunk adds a forward and a backward pass through $\varphi_\phi$ to the policy's own step. One pass of 24 action chunks takes 0.45 s, and the loop stops after 2.6 passes on average, for 62 action chunks and 1.2 s per decision point.

\subsection{Baselines}
\label{app:baseline-details}

Every baseline runs the same frozen policies, the same DDIM sampler, the same headset, and the same decision point detector, which pauses the robot for the operator and segments each sampled chunk. The preview baselines also share COMPASS's clustering, HDBSCAN with a minimum cluster size of 3, noise folded into the nearest cluster, and the medoid as representative. Each baseline therefore changes one aspect. Steering changes the interaction. Unguided sampling removes the guidance. Particle guidance keeps guidance but moves it in batch and out of the outcome space. Only COMPASS and the in-batch ablation of Figure~\ref{fig:q3-bars} use the outcome predictor. We tuned each baseline's free parameters by grid search on held-out states and report the setting that maximized that baseline's own success rate.

\paragraph{Policy steering}
We implement the point and partial trajectory inputs of Wang et al.~\cite{wang2025inference}. The operator places a point or draws a stroke in the point cloud, so both inputs are 3-dimensional in the pelvis frame rather than pixels on an image. The objective is the mean Euclidean distance, over the horizon, from the steered arm's tool center to the point or to the stroke. We lay the stroke along the chunk's frame offsets rather than its token index, so a coarse late token is matched to a late part of the stroke. We extend the published single arm implementation to both arms. The operator chooses which arm each input steers, the objective touches only that arm, and the two can be steered at once. Following the best policy steering variant from~\cite{wang2025inference}, we use the stochastic sampling variant with 4 MCMC steps per denoising step, which tolerated a wider range of guidance strength than plain guided diffusion. The gradient is taken in the normalized action space while the objective is in meters, so the guidance strength is large in absolute terms. We tried $\beta_{\mathrm{ITPS}} \in \{40, 60, 80, 100, 120\}$ and use $80$, the largest value that did not raise the OOD rate on held-out states. An input stays active for 2 s after the arm starts moving.

\paragraph{Unguided sampling}
We sample 128 chunks without guidance and cluster them under one of two metrics. The trajectory metric is the mean per step Euclidean distance between the two chunks' decoded end-effector positions, which is the distance a trajectory display would use. The outcome metric is the distance between the two chunks' outcomes under $f$, read at each chunk's own decision point. The cluster selection threshold is $r$ for the outcome metric and was tuned over $\{25, 50, 100, 150, 200\}$ mm for the trajectory metric. Comparing the two isolates what the outcome space contributes with no change to the sampler.

\paragraph{Particle guidance}
We use the fixed potential variant of Corso et al.~\cite{corso2024particle}. The kernel is an RBF with their bandwidth, the squared median distance from each particle to the others divided by $\log(N{-}1)$, computed per particle at every step. The output space variant applies the kernel to the flattened normalized chunk, the analogue of their pixel space. The end-effector variant decodes each chunk to its end-effector positions at every horizon step, applies the kernel there, and maps the repulsion back to the chunk by a vector Jacobian product, the analogue of their feature space. We set the repulsion coefficient to 50, the value among $\{10, 25, 50, 75, 100\}$ that gave the fewest OOD motions on held-out states. The budget of 128 action chunks is drawn as 8 batches of 16 with repulsion inside each batch. Outcomes are clustered with $f$, which gave both variants more valid modes than the trajectory metric. This family differs from COMPASS only in where and when repulsion acts.

\paragraph{Samples per decision point}
The operator study of Tables~\ref{tab:b1}--\ref{tab:b3} and Figure~\ref{fig:q3-bars} runs COMPASS at the deployment setting of Table~\ref{tab:hparams}. The offline study of Section~\ref{sec:exp-q2}, Tables~\ref{tab:modes}--\ref{tab:ablations}, and Figure~\ref{fig:sweeps} gives each baseline a fixed 128 chunks per decision point, drawn in one batch by unguided sampling and as 8 batches of 16 by particle guidance. COMPASS runs with the offline pass cap of Table~\ref{tab:hparams} and stops early, so it used $62 \pm 19$ chunks on average on \texttt{MealAssist} and never exceeded 128.

\end{document}